%% file: ldis_release.tex
\documentclass[10pt,onecolumn]{ldisreport}
\hypersetup{pdftitle={LDIS: Efficient Long-Context Training Data Synthesis via Interleaved Study}}
\usepackage{tikz}
\usetikzlibrary{positioning,calc,fit,backgrounds,arrows.meta,shapes.geometric,decorations.pathreplacing,decorations.pathmorphing}
\usepackage{wrapfig,multirow,breakcites,float,makecell}
\definecolor{nvgreen}{HTML}{5E9400}
\definecolor{questionblue}{HTML}{0072B2}
\definecolor{answerorange}{HTML}{D55E00}
\makeatletter
\DeclareRobustCommand{\tablecitep}[1]{{\fontsize{\f@size}{\f@baselineskip}\selectfont\citep{#1}}}
\makeatother

\title{LDIS: Efficient Long-Context Training Data Synthesis via Interleaved Study}
\author{Miao Lu$^{1,\dagger}$ \quad Zhiding Yu$^{2}$ \quad Jose Blanchet$^{1}$ \quad Oreste Villa$^{2}$ \quad Yaosheng Fu$^{2}$ \\
$^{1}$Stanford University \quad $^{2}$NVIDIA Research \quad $^{\dagger}$Work done during internship at NVIDIA
}

\date{}

\begin{document}

\begin{abstract}
{\large \textbf{Abstract.}}
Long-context modeling enables large language models to process complete documents, code repositories, and extended interaction histories. However, natural text provides sparse supervision for long-range dependencies, while recent hybrid models further face additional constraints from finite memory capacity. We propose \emph{Long-context training Data synthesis via Interleaved Study} (LDIS): A teacher generates question--answer (QA) pairs from growing document prefixes, which we then interleave with source text at the corresponding positions. This adds answer targets across the sequence that depend on earlier content, encouraging the recurrent layers to retain and use earlier information. We normalize document and answer losses separately to prevent document tokens from diluting answer supervision. Under matched student training token budgets, LDIS improves long-context performance across model sizes and teacher sources on two tasks: (i) adapting full attention to sliding-window attention, (ii) long context extension, while it largely maintains general capability. Ablations support interleaving and the loss design.
We also demonstrate a self-improvement loop without external teacher, using a model trained on unaugmented text to supervise a new student initialized from the same base checkpoint.
\end{abstract}

\maketitle

\input{figures/ldis_first_page_overview}
\input{sections/introduction}
\input{sections/related}
\input{sections/preliminaries}
\input{sections/methods}
\input{sections/experiments}
\input{sections/ablation}
\input{sections/conclusion}

\newpage

\input{references}
\newpage

\appendix

\begingroup
\linespread{1.0}\selectfont
\tableofcontents
\endgroup

\newpage

\input{sections/appendix/prolong}
\input{sections/appendix/seed_prompts}
\input{sections/appendix/qa_and_synthetic_data}
\input{sections/appendix/fa_layer_selection}
\input{sections/appendix/inference_efficiency}
\input{sections/appendix/related_work}

\end{document}

%% file: figures/ldis_first_page_overview.tex
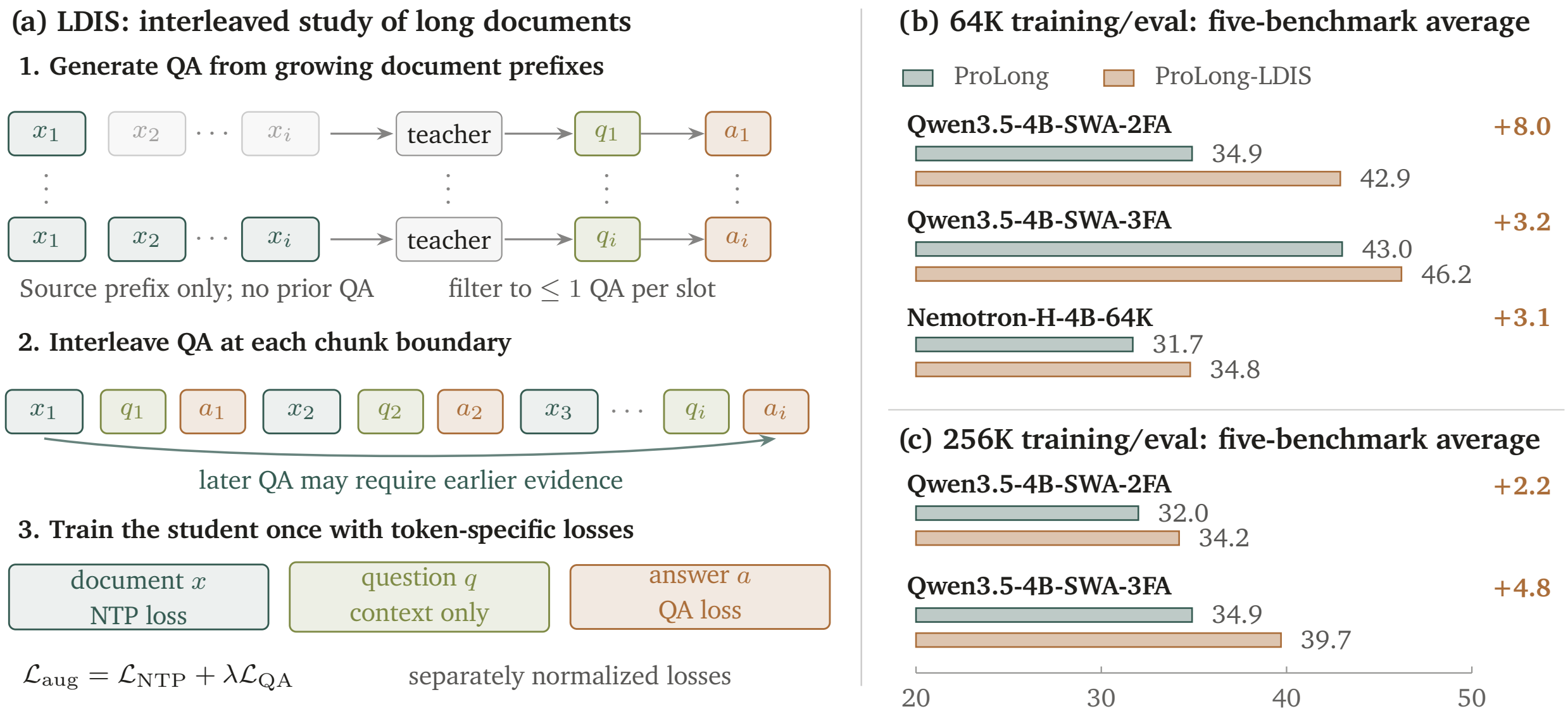
\begin{figure}[H]
\centering
\begingroup
\definecolor{heroDoc}{HTML}{345A51}
\definecolor{heroQuestion}{HTML}{7E8A45}
\definecolor{heroAnswer}{HTML}{AA6D39}
\definecolor{heroInk}{HTML}{1F1E1B}
\resizebox{\linewidth}{!}{\begin{tikzpicture}[
  x=1cm,y=1cm,
  font=\footnotesize,
  >={Stealth[length=1.8mm]},
  doc/.style={draw=heroDoc,fill=heroDoc!9,text=heroDoc,rounded corners=2pt,
    line width=0.55pt,minimum height=0.47cm,inner sep=1.5pt},
  question/.style={draw=heroQuestion,fill=heroQuestion!14,text=heroQuestion,
    rounded corners=2pt,line width=0.55pt,minimum height=0.47cm,inner sep=1.5pt},
  answer/.style={draw=heroAnswer,fill=heroAnswer!15,text=heroAnswer,
    rounded corners=2pt,line width=0.55pt,minimum height=0.47cm,inner sep=1.5pt},
  future/.style={draw=heroInk!23,fill=heroInk!3,text=heroInk!42,
    rounded corners=2pt,line width=0.45pt,minimum height=0.47cm,inner sep=1.5pt},
  smallhead/.style={font=\footnotesize\bfseries,text=heroInk,anchor=west},
  note/.style={font=\footnotesize,text=heroInk!75,anchor=west},
  barbase/.style={draw=heroDoc,fill=heroDoc!32,line width=0.5pt},
  bargpt/.style={draw=heroAnswer,fill=heroAnswer!40,line width=0.5pt}
]
\path[use as bounding box] (0,0) rectangle (17.15,7.60);
\draw[heroInk!22,line width=0.5pt] (9.43,0.16) -- (9.43,7.47);

\node[anchor=west,font=\small\bfseries,text=heroInk] at (0.12,7.31)
  {(a) LDIS: interleaved study of long documents};
\node[smallhead] at (0.20,6.83) {1. Generate QA from growing document prefixes};

\node[doc,minimum width=0.83cm] at (0.64,6.12) {$x_1$};
\node[future,minimum width=0.83cm] at (1.72,6.12) {$x_2$};
\node[font=\small,text=heroInk!55] at (2.45,6.12) {$\cdots$};
\node[future,minimum width=0.83cm] at (3.16,6.12) {$x_i$};
\draw[->,heroInk!55,line width=0.6pt] (3.70,6.12) -- (4.38,6.12);
\node[draw=heroInk!50,fill=heroInk!4,rounded corners=2pt,
  minimum width=1.12cm,minimum height=0.47cm,text=heroInk] at (4.98,6.12) {teacher};
\draw[->,heroInk!55,line width=0.6pt] (5.58,6.12) -- (6.32,6.12);
\node[question,minimum width=0.70cm] at (6.69,6.12) {$q_1$};
\draw[->,heroInk!55,line width=0.55pt] (7.05,6.12) -- (7.74,6.12);
\node[answer,minimum width=0.70cm] at (8.10,6.12) {$a_1$};

\foreach \xx in {0.64,4.98,6.69,8.10} {
  \node[rotate=90,font=\small,text=heroInk!55] at (\xx,5.55) {$\cdots$};
}

\node[doc,minimum width=0.83cm] at (0.64,4.98) {$x_1$};
\node[doc,minimum width=0.83cm] at (1.72,4.98) {$x_2$};
\node[font=\small,text=heroInk!55] at (2.45,4.98) {$\cdots$};
\node[doc,minimum width=0.83cm] at (3.16,4.98) {$x_i$};
\draw[->,heroInk!55,line width=0.6pt] (3.70,4.98) -- (4.38,4.98);
\node[draw=heroInk!50,fill=heroInk!4,rounded corners=2pt,
  minimum width=1.12cm,minimum height=0.47cm,text=heroInk] at (4.98,4.98) {teacher};
\draw[->,heroInk!55,line width=0.6pt] (5.58,4.98) -- (6.32,4.98);
\node[question,minimum width=0.70cm] at (6.69,4.98) {$q_i$};
\draw[->,heroInk!55,line width=0.55pt] (7.05,4.98) -- (7.74,4.98);
\node[answer,minimum width=0.70cm] at (8.10,4.98) {$a_i$};
\node[note] at (0.22,4.43) {Source prefix only; no prior QA};
\node[note] at (4.85,4.43) {filter to $\leq1$ QA per slot};

\node[smallhead] at (0.20,3.85) {2. Interleave QA at each chunk boundary};
\node[doc,minimum width=0.83cm] at (0.61,3.12) {$x_1$};
\node[question,minimum width=0.70cm] at (1.57,3.12) {$q_1$};
\node[answer,minimum width=0.70cm] at (2.43,3.12) {$a_1$};
\node[doc,minimum width=0.83cm] at (3.39,3.12) {$x_2$};
\node[question,minimum width=0.70cm] at (4.35,3.12) {$q_2$};
\node[answer,minimum width=0.70cm] at (5.21,3.12) {$a_2$};
\node[doc,minimum width=0.83cm] at (6.17,3.12) {$x_3$};
\node[font=\small,text=heroInk!55] at (6.93,3.12) {$\cdots$};
\node[question,minimum width=0.70cm] at (7.65,3.12) {$q_i$};
\node[answer,minimum width=0.70cm] at (8.51,3.12) {$a_i$};
\draw[->,heroDoc!75,line width=0.7pt]
  (0.61,2.83) .. controls (2.45,2.58) and (6.58,2.58) .. (8.51,2.83);
\node[font=\footnotesize,text=heroDoc] at (4.57,2.36)
  {later QA may require earlier evidence};

\node[smallhead] at (0.20,1.83) {3. Train the student once with token-specific losses};
\node[doc,minimum width=2.80cm,minimum height=0.69cm,align=center]
  at (1.63,1.12) {document $x$\\NTP loss};
\node[question,minimum width=2.80cm,minimum height=0.69cm,align=center]
  at (4.66,1.12) {question $q$\\context only};
\node[answer,minimum width=2.80cm,minimum height=0.69cm,align=center]
  at (7.69,1.12) {answer $a$\\QA loss};
\node[anchor=west,font=\footnotesize,text=heroInk] at (0.25,0.25)
  {$\mathcal{L}_{\mathrm{aug}}=\mathcal{L}_{\mathrm{NTP}}+\lambda\mathcal{L}_{\mathrm{QA}}$};
\node[note] at (4.42,0.25) {separately normalized losses};

\node[anchor=west,font=\small\bfseries,text=heroInk] at (9.70,7.31)
  {(b) 64K training/eval: five-benchmark average};
\draw[barbase] (9.88,6.635) rectangle (10.20,6.805);
\node[note] at (10.31,6.72) {ProLong};
\draw[bargpt] (12.05,6.635) rectangle (12.37,6.805);
\node[note] at (12.48,6.72) {ProLong-LDIS};

\foreach \model/\base/\ldis/\gain/\row in {
  Qwen3.5-4B-SWA-2FA/34.9/42.9/+8.0/6.20,
  Qwen3.5-4B-SWA-3FA/43.0/46.2/+3.2/5.17,
  Nemotron-H-4B-64K/31.7/34.8/+3.1/4.14
} {
  \pgfmathsetmacro{\xbase}{10.02+0.20*(\base-20)}
  \pgfmathsetmacro{\xldis}{10.02+0.20*(\ldis-20)}
  \pgfmathsetmacro{\ybasebottom}{\row-0.37}
  \pgfmathsetmacro{\ybasetop}{\row-0.22}
  \pgfmathsetmacro{\ybasecenter}{\row-0.295}
  \pgfmathsetmacro{\yldisbottom}{\row-0.64}
  \pgfmathsetmacro{\yldistop}{\row-0.49}
  \pgfmathsetmacro{\yldiscenter}{\row-0.565}
  \node[anchor=west,font=\footnotesize\bfseries,text=heroInk] at (9.80,\row) {\model};
  \node[anchor=east,font=\footnotesize\bfseries,text=heroAnswer] at (17.00,\row) {\gain};
  \draw[barbase] (10.02,\ybasebottom) rectangle (\xbase,\ybasetop);
  \draw[bargpt] (10.02,\yldisbottom) rectangle (\xldis,\yldistop);
  \node[note] at (\xbase+0.09,\ybasecenter) {\base};
  \node[note] at (\xldis+0.09,\yldiscenter) {\ldis};
}

\draw[heroInk!20,line width=0.45pt] (9.72,3.14) -- (17.02,3.14);
\node[anchor=west,font=\small\bfseries,text=heroInk] at (9.70,2.80)
  {(c) 256K training/eval: five-benchmark average};

\foreach \model/\base/\ldis/\gain/\row in {
  Qwen3.5-4B-SWA-2FA/32.0/34.2/+2.2/2.32,
  Qwen3.5-4B-SWA-3FA/34.9/39.7/+4.8/1.22
} {
  \pgfmathsetmacro{\xbase}{10.02+0.20*(\base-20)}
  \pgfmathsetmacro{\xldis}{10.02+0.20*(\ldis-20)}
  \pgfmathsetmacro{\ybasebottom}{\row-0.37}
  \pgfmathsetmacro{\ybasetop}{\row-0.22}
  \pgfmathsetmacro{\ybasecenter}{\row-0.295}
  \pgfmathsetmacro{\yldisbottom}{\row-0.64}
  \pgfmathsetmacro{\yldistop}{\row-0.49}
  \pgfmathsetmacro{\yldiscenter}{\row-0.565}
  \node[anchor=west,font=\footnotesize\bfseries,text=heroInk] at (9.80,\row) {\model};
  \node[anchor=east,font=\footnotesize\bfseries,text=heroAnswer] at (17.00,\row) {\gain};
  \draw[barbase] (10.02,\ybasebottom) rectangle (\xbase,\ybasetop);
  \draw[bargpt] (10.02,\yldisbottom) rectangle (\xldis,\yldistop);
  \node[note] at (\xbase+0.09,\ybasecenter) {\base};
  \node[note] at (\xldis+0.09,\yldiscenter) {\ldis};
}

\draw[heroInk!45,line width=0.45pt] (10.02,0.30) -- (16.02,0.30);
\foreach \tick in {20,30,40,50} {
  \pgfmathsetmacro{\xx}{10.02+0.20*(\tick-20)}
  \draw[heroInk!45,line width=0.45pt] (\xx,0.30) -- (\xx,0.37);
  \node[anchor=north,font=\footnotesize,text=heroInk!70] at (\xx,0.25) {\tick};
}
\end{tikzpicture}}
\caption{LDIS overview: (a) interleaved QA synthesis and training (Sections~\ref{sec:interleaved_study} and~\ref{sec:methods}); (b,c) five-benchmark averages under matched token budgets (Sections~\ref{sec:qwen} and~\ref{sec:nemotron}).}
\label{fig:first_page_overview}
\endgroup
\end{figure}

%% file: sections/introduction.tex
\section{Introduction}\label{sec:intro}

Processing extremely long contexts, e.g., complete documents, code repositories, extended interaction histories, is inarguably one of the core capabilities of large language models.
Standard transformers with full attention (FA) process long contexts by directly accessing preceding tokens, with computational and memory costs growing with the context length.
The state-space models (SSMs) and sliding-window attention (SWA) reduce these costs through finite-size recurrent memory blocks or local attention \citep{gu2024mambalineartimesequencemodeling,dao2024transformersssmsgeneralizedmodels,beltagy2020longformerlongdocumenttransformer}, which motivates recent hybrid models combining finite memory layers with full or sparse attention to support efficient long-context modeling \citep{de2024griffin,nvidia2025nemotronhfamilyaccurateefficient,kimiteam2025kimilinear,nvidia2025nemotron3nanoopen,team2026minicpm,qwen2026qwen35collection}.

A common approach to long-context training is to continually pretrain a short-context base model on long-context corpora \citep{xiong2024effective,fu2024dataengineering,gao2025train}.
However, longer sequences alone do not necessarily ensure stronger supervision for long-range dependencies.
Actually, most tokens in natural text are predictable from local contexts.
Predictions that truly require earlier evidence are sparse.
Moreover, training hybrid models further face additional challenges since their finite memory layers must learn to retain long-range information within a finite memory capacity.
In this work, we study how to synthesize long-context training data that can jointly address these two challenges.
Our core idea is to manually insert prediction targets that depend on earlier content \emph{densely across} the long sequence, so as to (i) bias towards more long-context dependencies; (ii) explicitly press the finite memory blocks to maintain useful information.

We propose \emph{\underline{L}ong-context training \underline{D}ata synthesis via \underline{I}nterleaved \underline{S}tudy} (LDIS), motivated by Cartridges' self-supervised QA for KV cache compression \citep{eyuboglu2025cartridges}.
In LDIS, a teacher generates QA pairs from continually growing document prefixes, which are interleaved at the end of the corresponding prefixes. We call these pairs \emph{prefix-grounded}: each is conditioned only on the text preceding its insertion point.
Inserted QAs manually introduce long-range dependencies on earlier content at multiple positions, and the answer targets encourage the finite-memory blocks to retain useful information during updates.
Also, we separately normalize document and answer losses to prevent answer supervision from being diluted by the document tokens.

We evaluate LDIS in two hybrid model settings: (i) fine-tuning adaptation to replace most FA layers in Qwen3.5 \citep{qwen2026qwen35collection} with SWA; (ii) extending Nemotron-H-4B-Base \citep{nvidia2025nemotronhfamilyaccurateefficient} from 8K context length to 64K.
We compare ProLong \citep{gao2025train} with LDIS-augmented data across different model sizes and multiple teacher sources.
LDIS raises the average long-context score (see Section~\ref{sec:exp_details_results}) from 34.9 to 39.7 for Qwen3.5-4B-SWA after 256K adaptation, and from 31.7 to 34.8 for Nemotron-H-4B after extension and instruction tuning, relative to ProLong.
Various ablations support our interleaving method and loss design. We also explore self-improvement without an external teacher: supervision generated by a ProLong-trained Nemotron model improves the long-context performance in a new student initialized from the same 8K base checkpoint. Our method also largely maintains the overall general capability relative to ProLong.

%% file: sections/related.tex
\paragraph{Related work.}
We adopt the ProLong \citep{gao2025train} dataset and modify only the supervision that each training sequence carries.
LADM and LongAttn select texts with long-range dependencies \citep{chen2025ladm,wu2025longattn}. NExtLong and Untie the Knots restructure documents \citep{gao2025nextlong,tian2025untie}, and LDIS can add QA supervision about the content to either construction (Table~\ref{tab:synthetic_main}).
Instruction Pre-Training appends generated QA pairs after each text \citep{cheng2024instructionpretraining}. LDIS interleaves them throughout the source document.
Cartridges uses synthetic QA to optimize a corpus-specific KV cache with the model frozen \citep{eyuboglu2025cartridges}. LDIS trains shared model parameters across documents with a separately normalized answer loss. Appendix~\ref{sec:appendix-related-work} discusses additional work on synthetic instruction data and architectural adaptation.

%% file: sections/preliminaries.tex
\section{Preliminaries and Methods}

\subsection{Efficient Attention Blocks and Hybrid Architectures}

Consider a token sequence $x_{1:L}=(x_1,\ldots,x_L)$ of length $L$, where $t\in\{1,\ldots,L\}$ indexes the token position.
For a given layer, let $\mathbf{h}_t\in\mathbb{R}^{d}$ denote the input hidden representation at position $t$, from which the key, query, and value vectors $\mathbf{k}_t,\mathbf{q}_t\in\mathbb{R}^{d_k}$ and $\mathbf{v}_t\in\mathbb{R}^{d_v}$ are derived.
For recurrent blocks, we use $\mathbf{S}_t\in\mathbb{R}^{d_k\times d_v}$ to denote the hidden state after processing token $t$.
The key efficiency distinction between full attention (FA) and SSM or SWA is whether the layer stores and processes the entire previous token history, as in FA, or compresses the past into a fixed-size recurrent state (SSM) or through only a bounded local window (SWA).

\paragraph{State-space and recurrent memory blocks.}
We adopt the fixed-size recurrent-memory view of recent linear recurrent attention models \citep{katharopoulos2020transformersrnnsfastautoregressive,dao2024transformersssmsgeneralizedmodels,yang2024gateddeltanetworks}.
For one head, let $\mathbf{S}_t$ denote the memory state with readout $\mathbf{o}_t=\mathbf{S}_t^\top\mathbf{q}_t$.
The main design choice is the recurrent rule for $\mathbf{S}_t$.
Mamba-2 \citep{dao2024transformersssmsgeneralizedmodels}, under the above recurrent-memory framework, uses a decayed additive write,
\begin{align*}
    \mathbf{S}_t=\alpha_t\mathbf{S}_{t-1}+\mathbf{k}_t\mathbf{v}_t^\top,\quad \text{where}\quad \alpha_t\in(0,1].
\end{align*}
The data-dependent scalar decay $\alpha_t$ controls the memory forgetting, decaying $\prod_{i=\ell+1}^t\alpha_i$ from the time of writing $\ell$ to the current time $t$.
Then Gated DeltaNet \citep{yang2024gateddeltanetworks} keeps the same readout and gated decay but replaces the vanilla additive writing with a delta edit \citep{widrow1960adaptive,schlag2021lineartransformersfastweight,yang2024parallelizinglineartransformersdelta}.
With an additional write step size $\beta_t\in[0,1]$, its update rule is
\begin{align*}
    \mathbf{S}_t
    =
    \alpha_t\mathbf{S}_{t-1}
    +\beta_t\mathbf{k}_t\Bigl(\mathbf{v}_t-(\alpha_t\mathbf{S}_{t-1})^\top\mathbf{k}_t\Bigr)^\top
    =\alpha_t\bigl(\mathbf{I}-\beta_t\mathbf{k}_t\mathbf{k}_t^\top\bigr)\mathbf{S}_{t-1}
    +\beta_t\mathbf{k}_t\mathbf{v}_t^\top.
\end{align*}
In summary, a typical SSM-style block maintains a \emph{fixed-size} recurrent state that is updated at each step by decayed writing of the current key-value pair.
Therefore, effective long-context modeling via SSMs relies on its capacity to properly retain and propagate useful information in the recurrent state across long token spans.

\paragraph{Sliding window attention.}
Sliding window attention (SWA), a special sparse softmax attention mechanism, keeps the softmax-attention computation but restricts it to a local window of size $w\in\mathbb{N}$ \citep{beltagy2020longformerlongdocumenttransformer}.
\begin{align*}
    \mathbf{o}_t
    =
    \sum_{i\in\mathcal{W}_t}
    \operatorname{softmax}_{i\in\mathcal{W}_t}\bigl(\mathbf{q}_t^\top\mathbf{k}_i/\sqrt{d_k}\bigr)\mathbf{v}_i,\quad \text{where}\quad \mathcal{W}_t=\{i\mid t-w+1\le i\le t\}.
\end{align*}
SWA reduces the computational cost from quadratic $\mathcal{O}(L^2)$ of FA to $\mathcal{O}(Lw)$ per layer, with $\mathcal{O}(w)$ cache cost.

\paragraph{Hybrid architectures.}
Many recent efficient long-context models adopt hybrid architectures that interleave SSM layers with sparse or full softmax attention layers, such as Mamba-2 \citep{dao2024transformersssmsgeneralizedmodels}, Gated DeltaNet \citep{yang2024gateddeltanetworks}, Nemotron-H \citep{nvidia2025nemotronhfamilyaccurateefficient}, Kimi Linear with Kimi Delta Attention \citep{kimiteam2025kimilinear}, MiniCPM-Sala \citep{team2026minicpm} and Qwen3.5 \citep{qwen2026qwen35collection}.
For long-context modeling, this creates a natural complementarity:
SSM layers provide highly efficient compressed global memory, whereas a few softmax attention layers preserve high-fidelity interactions.

\subsection{LDIS: Long-context Data Synthesis via Interleaved Study}\label{sec:interleaved_study}

In natural document text, many tokens are predictable from nearby context, while targets requiring distant evidence can be sparse.
LDIS supplements these documents with prefix-grounded QA pairs interleaved at multiple positions.
In all the recipe names below, ``IS'' abbreviates Interleaved Study.
Our motivation draws on the self-study distillation of \citet{eyuboglu2025cartridges}, which trains a compact, corpus-specific KV-cache using synthetic questions. The shared intuition is to make a bounded representation of document information useful for later queries. We apply this idea to training model parameters, where the finite-memory layers must learn to retain useful evidence through successive updates.
In the following, we formulate LDIS with a student model $\pi_s$ and a teacher model $\pi_t$, specified for each experimental setting below.

\paragraph{Component 1: Prefix-grounded QA generation and interleaving.} The teacher $\pi_t$ generates QA pairs from successive document prefixes. Unlike corpus-specific KV-cache compression, the resulting targets guide training of the student $\pi_s$ across documents.
For a sampled document $\mathcal{C}=(x_1,\ldots,x_L)$, assume for simplicity that the chunk size $\ell$ divides $L$. We split $\mathcal{C}$ into $K=L/\ell$ equal chunks and generate prefix-grounded questions $\mathcal{Q}(\mathcal{C},\pi_t)=\{q_i\}_{i=1}^{K}$ via
\begin{align}\label{eq:q_generation}
    q_i\sim \pi_t\big(\cdot \big| (x_{1},\cdots, x_{i\ell}) \oplus p_\mathcal{Q} \big)\quad \text{for}\quad i=1,\ldots,K.
\end{align}
Here $p_\mathcal{Q}$ is a carefully designed prompt for question generation, independent of $\mathcal{C}$, and $\oplus$ denotes concatentation.
The prompt $p_\mathcal{Q}$ encourages questions that help retain and propagate information across the long contexts.
See discussions later.
Given $\mathcal{Q}(\mathcal{C},\pi_t)$, we then generate the corresponding answers $\mathcal{A}(\mathcal{C},\pi_t)=\{a_i\}_{i=1}^{K}$, where
\begin{align}\label{eq:a_generation}
    a_i\sim \pi_t\big(\cdot \big| (x_{1},\cdots, x_{i\ell}) \oplus q_i \big)\quad \text{for}\quad i=1,\ldots,K.
\end{align}
In practice, for each document $\mathcal{C}$ and QA position $i\in\{1,\ldots,K\}$, we generate multiple QA candidates and filter them as detailed in Section~\ref{sec:methods}.

We make two remarks here.
Firstly, the QAs are \emph{not} necessarily grounded only on the last $\ell$ tokens, but can be based on the entire context $(x_{1},\cdots, x_{i\ell})$ for seek of long-context information retaining and retrieving.
Secondly, when generating $(q_j, a_j)$, the teacher model $\pi_t$ does not see those previous QAs $\{(q_i, a_i)\}_{i<j}$.
On the one hand, this prevents teacher from conditioning on the previous questions to generate semantically similar QAs.
On the other hand, it also helps to improve the efficiency of the QA generation process via parallelization.
Finally, we interleave the QA pairs with the original chunks and retain the first $L$ tokens for training. This gives
\begin{align}
    \widetilde{\mathcal{C}}=(\widetilde{x}_1,\ldots,\widetilde{x}_L):=\bigl[x_{1:\ell}\oplus q_1\oplus a_1\oplus x_{\ell+1:2\ell}\oplus q_2\oplus a_2\oplus\cdots\oplus x_{(K-1)\ell+1:L}\oplus q_K\oplus a_K\bigr]_{1:L}.
\end{align}

See Figure~\ref{fig:interleaved_study} for an illustration of the whole process.
Intuitively, LDIS changes the distribution of training prefixes by adding answer targets throughout the document. When those answers require more distant evidence, they encourage finite-state recurrent layers to better retain and use earlier information after successive state updates.

For the full training dataset $\mathcal{D}=\{\mathcal{C}^{(n)}\}_{n=1}^N$, we apply LDIS to a chosen subset $\mathcal{D}_\text{studied}\subset\mathcal{D}$ to obtain the augmented dataset $\widetilde{\mathcal{D}}_{\text{studied}}=\{\widetilde{\mathcal{C}}^{(n)}\}_{\mathcal{C}^{(n)}\in\mathcal{D}_\text{studied}}$.
We keep the rest $\mathcal{D}_\text{un}=\mathcal{D}\setminus\mathcal{D}_{\text{studied}}$ unchanged, and define the final augmented dataset as $\widetilde{\mathcal{D}}=\widetilde{\mathcal{D}}_{\text{studied}}\cup \mathcal{D}_{\text{un}}$.
For each augmented document $\widetilde{\mathcal{C}}^{(n)}\in\widetilde{\mathcal{D}}_{\text{studied}}$, the following masks identify the source of the token at position $t$ after truncation.
\begin{align}
    \mathbf{1}^{(n)}_{t,\text{orig}}&:=\mathbf{1}\bigl\{\widetilde{x}^{(n)}_t\text{ is an original document token}\bigr\},\qquad \mathbf{1}^{(n)}_{t,\text{ans}}:=\mathbf{1}\bigl\{\widetilde{x}^{(n)}_t\text{ is an inserted answer token}\bigr\}.
\end{align}
Both masks are zero at question positions. For unaugmented documents $\mathcal{C}^{(n)}\in\mathcal{D}_\text{un}$, we set $\mathbf{1}^{(n)}_{t,\text{orig}}=1$ and $\mathbf{1}^{(n)}_{t,\text{ans}}=0$ for all $t$.

\input{figures/self_study_augmentation}

\paragraph{Component 2: Separately normalized document and answer losses.}
To utilize the augmented data $\widetilde{\mathcal{D}}$, we further design a QA-augmented training loss for the student model. Specifically, we define a weighted combination of a masked next token prediction loss and a masked answer distillation loss,
\begin{align}
    \mathcal{L}_{\mathrm{aug}}(\pi_s;\widetilde{\mathcal{D}})&: = \mathcal{L}_{\mathrm{NTP}}(\pi_s;\widetilde{\mathcal{D}}) + \lambda\cdot \mathcal{L}_{\mathrm{QA}}(\pi_s;\widetilde{\mathcal{D}}_\text{studied}),
\end{align}
where the two losses $\mathcal{L}_{\mathrm{NTP}}$ and $\mathcal{L}_{\mathrm{QA}}$ are defined as follows respectively,
\begin{align}
    &\mathcal{L}_{\mathrm{NTP}}(\pi_s;\widetilde{\mathcal{D}}) :=\frac{1}{\sum_{n,t=1}^{N,L}\mathbf{1}^{(n)}_{t, \text{orig}}}\cdot\bigg(\sum_{\widetilde{\mathcal{D}}_{\text{studied}}}\sum_{t=1}^L- \mathbf{1}^{(n)}_{t, \text{orig}}\cdot \log \pi_s\big(\widetilde{x}^{(n)}_{t}\big|\widetilde{x}^{(n)}_{<t}\big) + \sum_{\mathcal{D}_{\text{un}}}\sum_{t=1}^L-\log \pi_s\big(x^{(n)}_{t}\big|x^{(n)}_{<t}\big) \bigg),\notag \\
    &\mathcal{L}_{\mathrm{QA}}(\pi_s;\widetilde{\mathcal{D}}_\text{studied}) := \frac{1}{\sum_{\mathcal{D}_\text{studied}}\sum_{t=1}^L\mathbf{1}^{(n)}_{t, \text{ans}}}\cdot \sum_{\widetilde{\mathcal{D}}_\text{studied}}\sum_{t=1}^{L}-\mathbf{1}^{(n)}_{t, \text{ans}}\cdot \log \pi_s\big(\widetilde{x}_t^{(n)}\big|\widetilde{x}^{(n)}_{<t}\big).\label{eq:loss}
\end{align}
For the $j$-th token of answer $a_i$ at position $u$ in $\widetilde{\mathcal{C}}$, we can replace the cross-entropy (CE) term in~\eqref{eq:loss} with
$D_{\mathrm{KL}}\bigl(\pi_t(\cdot\mid x_{1:i\ell}\oplus q_i\oplus a_{i,<j})\,\|\,\pi_s(\cdot\mid\widetilde{x}_{<u})\bigr)$, approximated using the teacher's top 20 probabilities.
The student sees earlier QA pairs, which the teacher omits to enable parallel generation.
In our experiments (Sections~\ref{sec:qwen} and~\ref{sec:nemotron}), we mainly use CE for Qwen3.5 and KL for Nemotron-H, with CE for all GPT-5-Nano answers.

We remark the loss design  \eqref{eq:loss} as follows.
Firstly, the two losses are balanced through a weighting hyperparameter $\lambda$, and most importantly, the answer distillation loss is averaged on its own token length, which is typically much shorter than the original document length $L$, thus preventing the QA loss from being overwhelmed by the main next token prediction loss.
Secondly, to implement the additional answer distillation loss, we only need to forward the student model $\pi_s$ on the augmented data $\widetilde{\mathcal{D}}_\text{studied}$ once since the answer tokens are already inserted into the original context.
Therefore, in a token-budget controlled regime, this does not incur additional \emph{training} compute.
We illustrate the whole data synthesis pipeline in Figure~\ref{fig:interleaved_study}.

%% file: figures/self_study_augmentation.tex
\begingroup
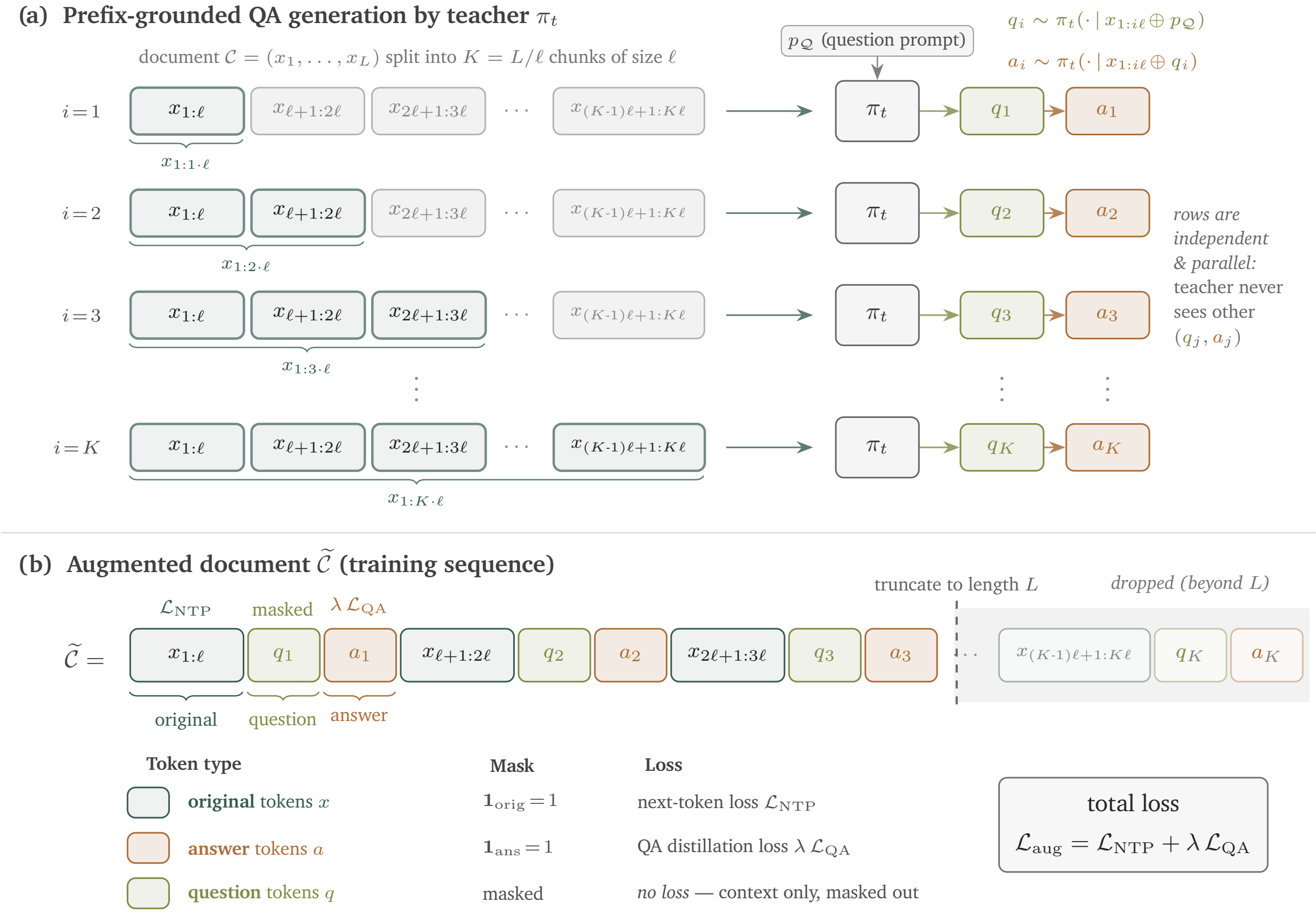
\begin{figure}[!t]
\centering
\definecolor{nvgreen}{HTML}{345A51}
\definecolor{qC}{HTML}{7E8A45}
\definecolor{aC}{HTML}{AA6D39}
\definecolor{docink}{HTML}{1F1E1B}
\colorlet{prefixgreen}{nvgreen}
\colorlet{origgray}{nvgreen}
\colorlet{qcol}{qC}
\colorlet{answerorange}{aC}
\DeclareRobustCommand{\qobj}{\ensuremath{{\color{qcol}q}}}
\DeclareRobustCommand{\aobj}{\ensuremath{{\color{answerorange}a}}}
\DeclareRobustCommand{\qitem}[1]{\ensuremath{{\color{qcol}q}_{#1}}}
\DeclareRobustCommand{\aitem}[1]{\ensuremath{{\color{answerorange}a}_{#1}}}
\colorlet{qfill}{qcol!12}
\colorlet{afill}{answerorange!14}
\colorlet{ofill}{origgray!8}
\resizebox{\textwidth}{!}{\begin{tikzpicture}[
  font=\sffamily,
  every node/.style={transform shape},
  >={Stealth[length=2.2mm]},
  thin,
  chunk/.style={draw=origgray, line width=0.6pt, fill=ofill, rounded corners=3pt,
                minimum height=6.2mm, text=docink, inner sep=0pt, font=\footnotesize},
  chunkf/.style={draw=black!30, line width=0.6pt, fill=black!5, rounded corners=3pt,
                minimum height=6.2mm, text=black!48, inner sep=0pt, font=\footnotesize},
  qblock/.style={draw=qcol, line width=0.6pt, fill=qfill, rounded corners=3pt,
                minimum height=6.2mm, text=qcol, inner sep=0pt, font=\footnotesize},
  ablock/.style={draw=answerorange, line width=0.6pt, fill=afill, rounded corners=3pt,
                minimum height=6.2mm, text=answerorange, inner sep=0pt, font=\footnotesize},
  teacher/.style={draw=black!60, line width=0.6pt, fill=black!4, rounded corners=3pt,
                minimum height=8mm, minimum width=11mm, font=\small, text=black!80},
  hdr/.style={font=\small\bfseries, text=black!75},
  aux/.style={font=\scriptsize, text=black!55},
]

\def\rowsep{1.35}

\newcommand{\xKlbl}{\scriptsize$x_{(K\text{-}1)\ell+1:K\ell}$}

\def\yI{0}
\def\yII{-\rowsep}
\def\yIII{-2*\rowsep}
\def\yIV{-3*\rowsep - 0.4}

\newcommand{\tchunk}[5]{
  \node[#1, minimum width={(#3-#2)*1cm}, anchor=west] at (#2,#4) {#5};
}

\begin{scope}
  \tchunk{chunkf}{1.6}{3.1}{\yI}{$x_{\ell+1:2\ell}$}
  \tchunk{chunkf}{3.2}{4.7}{\yI}{$x_{2\ell+1:3\ell}$}
  \node[font=\footnotesize, text=black!45] at (5.15,\yI) {$\cdots$};
  \tchunk{chunkf}{5.6}{7.6}{\yI}{\xKlbl}
  \node[chunk, draw=prefixgreen!70, line width=0.9pt, fill=prefixgreen!8,
        minimum width={1.5*1cm}, anchor=west, text=docink] at (0.0,\yI) {$x_{1:\ell}$};
  \draw[decorate, decoration={brace, amplitude=3pt, mirror, raise=1pt}, prefixgreen!80, line width=0.5pt]
        (0.0,{\yI-0.34}) -- (1.5,{\yI-0.34});
  \node[aux, text=prefixgreen, anchor=north] at (0.75,{\yI-0.5}) {$x_{1:1\cdot\ell}$};
\end{scope}

\begin{scope}
  \tchunk{chunkf}{3.2}{4.7}{\yII}{$x_{2\ell+1:3\ell}$}
  \node[font=\footnotesize, text=black!45] at (5.15,\yII) {$\cdots$};
  \tchunk{chunkf}{5.6}{7.6}{\yII}{\xKlbl}
  \node[chunk, draw=prefixgreen!70, line width=0.9pt, fill=prefixgreen!8,
        minimum width={1.5*1cm}, anchor=west, text=docink] at (0.0,\yII) {$x_{1:\ell}$};
  \node[chunk, draw=prefixgreen!70, line width=0.9pt, fill=prefixgreen!8,
        minimum width={1.5*1cm}, anchor=west, text=docink] at (1.6,\yII) {$x_{\ell+1:2\ell}$};
  \draw[decorate, decoration={brace, amplitude=3pt, mirror, raise=1pt}, prefixgreen!80, line width=0.5pt]
        (0.0,{\yII-0.34}) -- (3.1,{\yII-0.34});
  \node[aux, text=prefixgreen, anchor=north] at (1.55,{\yII-0.5}) {$x_{1:2\cdot\ell}$};
\end{scope}

\begin{scope}
  \node[font=\footnotesize, text=black!45] at (5.15,\yIII) {$\cdots$};
  \tchunk{chunkf}{5.6}{7.6}{\yIII}{\xKlbl}
  \node[chunk, draw=prefixgreen!70, line width=0.9pt, fill=prefixgreen!8,
        minimum width={1.5*1cm}, anchor=west, text=docink] at (0.0,\yIII) {$x_{1:\ell}$};
  \node[chunk, draw=prefixgreen!70, line width=0.9pt, fill=prefixgreen!8,
        minimum width={1.5*1cm}, anchor=west, text=docink] at (1.6,\yIII) {$x_{\ell+1:2\ell}$};
  \node[chunk, draw=prefixgreen!70, line width=0.9pt, fill=prefixgreen!8,
        minimum width={1.5*1cm}, anchor=west, text=docink] at (3.2,\yIII) {$x_{2\ell+1:3\ell}$};
  \draw[decorate, decoration={brace, amplitude=3pt, mirror, raise=1pt}, prefixgreen!80, line width=0.5pt]
        (0.0,{\yIII-0.34}) -- (4.7,{\yIII-0.34});
  \node[aux, text=prefixgreen, anchor=north] at (2.35,{\yIII-0.5}) {$x_{1:3\cdot\ell}$};
\end{scope}

\begin{scope}
  \node[chunk, draw=prefixgreen!70, line width=0.9pt, fill=prefixgreen!8,
        minimum width={1.5*1cm}, anchor=west, text=docink] at (0.0,\yIV) {$x_{1:\ell}$};
  \node[chunk, draw=prefixgreen!70, line width=0.9pt, fill=prefixgreen!8,
        minimum width={1.5*1cm}, anchor=west, text=docink] at (1.6,\yIV) {$x_{\ell+1:2\ell}$};
  \node[chunk, draw=prefixgreen!70, line width=0.9pt, fill=prefixgreen!8,
        minimum width={1.5*1cm}, anchor=west, text=docink] at (3.2,\yIV) {$x_{2\ell+1:3\ell}$};
  \node[font=\footnotesize, text=black!50] at (5.15,\yIV) {$\cdots$};
  \node[chunk, draw=prefixgreen!70, line width=0.9pt, fill=prefixgreen!8,
        minimum width={2.0*1cm}, anchor=west, text=docink] at (5.6,\yIV) {\xKlbl};
  \draw[decorate, decoration={brace, amplitude=3pt, mirror, raise=1pt}, prefixgreen!80, line width=0.5pt]
        (0.0,{\yIV-0.34}) -- (7.6,{\yIV-0.34});
  \node[aux, text=prefixgreen, anchor=north] at (3.8,{\yIV-0.5}) {$x_{1:K\cdot\ell}$};
\end{scope}

\node[aux, anchor=east, text=black!70] at (-0.25,\yI)   {$i\!=\!1$};
\node[aux, anchor=east, text=black!70] at (-0.25,\yII)  {$i\!=\!2$};
\node[aux, anchor=east, text=black!70] at (-0.25,\yIII) {$i\!=\!3$};
\node[aux, anchor=east, text=black!70] at (-0.25,\yIV)  {$i\!=\!K$};

\def\teachX{9.9}
\node[teacher, anchor=center] (tA)  at (\teachX,\yI)   {$\pi_t$};
\node[teacher, anchor=center] (tB)  at (\teachX,\yII)  {$\pi_t$};
\node[teacher, anchor=center] (tC)  at (\teachX,\yIII) {$\pi_t$};
\node[teacher, anchor=center] (tK) at (\teachX,\yIV) {$\pi_t$};

\draw[->, prefixgreen!80, line width=0.6pt] (7.9,\yI)   -- (9.05,\yI);
\draw[->, prefixgreen!80, line width=0.6pt] (7.9,\yII)  -- (9.05,\yII);
\draw[->, prefixgreen!80, line width=0.6pt] (7.9,\yIII) -- (9.05,\yIII);
\draw[->, prefixgreen!80, line width=0.6pt] (7.9,\yIV)  -- (9.05,\yIV);

\node[draw=black!40, fill=black!4, rounded corners=2.4pt, inner sep=2.5pt,
      font=\scriptsize, text=black!70, anchor=south] (pqtag) at (\teachX,{\yI+0.72})
      {$p_{\mathcal{Q}}$ \scriptsize(question prompt)};
\draw[->, black!50, line width=0.5pt] (pqtag.south) -- (tA.north);

\def\qX{11.55}
\def\aX{12.95}
\foreach \yy/\ii/\tt in {\yI/1/tA, \yII/2/tB, \yIII/3/tC}{
  \node[qblock, minimum width=1.1cm, anchor=center] (q\ii) at (\qX,\yy) {$\qitem{\ii}$};
  \node[ablock, minimum width=1.1cm, anchor=center] (a\ii) at (\aX,\yy) {$\aitem{\ii}$};
  \draw[->, qcol!80, line width=0.6pt] (\tt.east) -- (q\ii.west);
  \draw[->, answerorange!85, line width=0.6pt] (q\ii.east) -- (a\ii.west);
}
\node[qblock, minimum width=1.1cm, anchor=center] (qK) at (\qX,\yIV) {$\qitem{K}$};
\node[ablock, minimum width=1.1cm, anchor=center] (aK) at (\aX,\yIV) {$\aitem{K}$};
\draw[->, qcol!80, line width=0.6pt] (tK.east) -- (qK.west);
\draw[->, answerorange!85, line width=0.6pt] (qK.east) -- (aK.west);

\def\ydots{(\yIII+\yIV)/2}
\node[font=\small, text=black!45] at (3.8,{\ydots})      {$\vdots$};
\node[font=\small, text=black!45] at (\qX,{\ydots})      {$\vdots$};
\node[font=\small, text=black!45] at (\aX,{\ydots})      {$\vdots$};

\node[aux, anchor=south west, text=qcol] at (11.5,{\yI+0.95}) {$\qitem{i}\sim\pi_t(\cdot\,|\,x_{1:i\ell}\!\oplus\!\, p_{\mathcal{Q}})$};
\node[aux, anchor=west, text=answerorange] at (11.5,{\yI+0.65}) {$\aitem{i}\sim\pi_t(\cdot\,|\,x_{1:i\ell}\!\oplus\!\, \qitem{i})$};

\node[aux, anchor=west, text=black!60, align=left] at (13.7,{(\yI+\yIV)/2})
  {\textit{rows are}\\ \textit{independent}\\ \textit{\& parallel:}\\ teacher never\\ sees other\\ $(\qitem{j},\aitem{j})$};

\node[hdr, anchor=west] at (-1.6,{\yI+1.25}) {(a)\ \ Prefix-grounded QA generation by teacher $\pi_t$};
\node[aux, anchor=west, text=black!55] at (0,{\yI+0.7})
  {document $\mathcal{C}=(x_1,\dots,x_L)$ split into $K=L/\ell$ chunks of size $\ell$};

\def\yBase{-7.2}

\newcommand{\bblock}[5]{
  \node[#1, minimum width={(#3-#2)*1cm}, minimum height=#5, anchor=west] at (#2,\yBase) {#4};
}

\bblock{chunk}{0.00}{1.50}{$x_{1:\ell}$}{7mm}
\bblock{chunk}{3.58}{5.08}{$x_{\ell+1:2\ell}$}{7mm}
\bblock{chunk}{7.16}{8.66}{$x_{2\ell+1:3\ell}$}{7mm}
\bblock{qblock}{1.56}{2.51}{$\qitem{1}$}{7mm}
\bblock{qblock}{5.14}{6.09}{$\qitem{2}$}{7mm}
\bblock{qblock}{8.72}{9.67}{$\qitem{3}$}{7mm}
\bblock{ablock}{2.57}{3.52}{$\aitem{1}$}{7mm}
\bblock{ablock}{6.15}{7.10}{$\aitem{2}$}{7mm}
\bblock{ablock}{9.73}{10.68}{$\aitem{3}$}{7mm}
\node[font=\footnotesize, text=black!45] at (11.09,\yBase) {$\cdots$};

\begin{scope}[on background layer]
  \fill[black!7] (10.92,{\yBase+0.62}) rectangle (15.62,{\yBase-0.62});
\end{scope}
\bblock{chunk, draw=origgray!45, fill=origgray!4, text=black!50}{11.50}{13.50}{\xKlbl}{7mm}
\bblock{qblock, draw=qcol!45, fill=qcol!5, text=black!50}{13.56}{14.51}{$\qitem{K}$}{7mm}
\bblock{ablock, draw=answerorange!45, fill=answerorange!5, text=black!50}{14.57}{15.52}{$\aitem{K}$}{7mm}
\begin{scope}[on background layer]
  \fill[white, opacity=0.32] (10.92,{\yBase+0.62}) rectangle (15.62,{\yBase-0.62});
\end{scope}

\node[hdr, anchor=west] at (-1.6,{\yBase+1.22}) {(b)\ \ Augmented document $\widetilde{\mathcal{C}}$ (training sequence)};
\node[anchor=east, font=\small, text=black!75] at (-0.2,\yBase) {$\widetilde{\mathcal{C}}=$};

\def\cutX{10.95}
\draw[dashed, black!60, line width=0.8pt] (\cutX,{\yBase+0.72}) -- (\cutX,{\yBase-0.72});
\node[aux, text=black!62, anchor=south, fill=white, inner sep=1.5pt] at (\cutX,{\yBase+0.74}) {truncate to length $L$};
\node[aux, text=black!55, anchor=south, font=\scriptsize\itshape] at (14.05,{\yBase+0.7}) {dropped (beyond $L$)};

\def\yBr{\yBase-0.45}
\draw[decorate, decoration={brace, amplitude=3pt, mirror, raise=1pt}, origgray, line width=0.5pt]
  (0.00,\yBr) -- (1.50,\yBr);
\draw[decorate, decoration={brace, amplitude=3pt, mirror, raise=1pt}, qcol, line width=0.5pt]
  (1.56,\yBr) -- (2.51,\yBr);
\draw[decorate, decoration={brace, amplitude=3pt, mirror, raise=1pt}, answerorange, line width=0.5pt]
  (2.57,\yBr) -- (3.52,\yBr);
\node[aux, text=origgray,      anchor=north] at (0.75,{\yBr-0.18}) {original};
\node[aux, text=qcol,  anchor=north] at (2.03,{\yBr-0.18}) {question};
\node[aux, text=answerorange,  anchor=north] at (3.04,{\yBr-0.18}) {answer};

\node[aux, text=origgray,     anchor=south, font=\scriptsize] at (0.75,{\yBase+0.40}) {$\mathcal{L}_{\mathrm{NTP}}$};
\node[aux, text=qcol, anchor=south, font=\scriptsize] at (2.03,{\yBase+0.40}) {masked};
\node[aux, text=answerorange, anchor=south, font=\scriptsize] at (3.04,{\yBase+0.40}) {$\lambda\,\mathcal{L}_{\mathrm{QA}}$};

\def\yLg{\yBase-1.95}
\def\dyLg{0.6}
\newcommand{\swatch}[3]{
  \node[#3, minimum width=0.55cm, minimum height=4mm, inner sep=0pt] at (#1,#2) {};
}
\node[aux, anchor=west, text=black!75, font=\scriptsize\bfseries] at (0.1,{\yLg+0.5}) {Token type};
\node[aux, anchor=west, text=black!75, font=\scriptsize\bfseries] at (4.65,{\yLg+0.5}) {Mask};
\node[aux, anchor=west, text=black!75, font=\scriptsize\bfseries] at (6.7,{\yLg+0.5}) {Loss};
\def\colSw{0.25}\def\colTy{0.65}\def\colMk{4.55}\def\colLo{6.6}
\foreach \r/\sty/\ty/\mk/\lo in {
   0/chunk/{\textcolor{origgray}{\textbf{original} tokens $x$}}/{$\mathbf{1}_{\mathrm{orig}}\!=\!1$}/{next-token loss $\mathcal{L}_{\mathrm{NTP}}$},
   1/ablock/{\textcolor{answerorange}{\textbf{answer} tokens $\aobj$}}/{$\mathbf{1}_{\mathrm{ans}}\!=\!1$}/{QA distillation loss $\lambda\,\mathcal{L}_{\mathrm{QA}}$},
   2/qblock/{\textcolor{qcol}{\textbf{question} tokens $\qobj$}}/{masked}/{\emph{no loss} --- context only, masked out}
}{
  \swatch{\colSw}{\yLg-\r*\dyLg}{\sty}
  \node[aux, anchor=west, text=black!80] at (\colTy,{\yLg-\r*\dyLg}) {\ty};
  \node[aux, anchor=west, text=black!70] at (\colMk,{\yLg-\r*\dyLg}) {\mk};
  \node[aux, anchor=west, text=black!70] at (\colLo,{\yLg-\r*\dyLg}) {\lo};
}

\node[draw=black!55, line width=0.6pt, rounded corners=3pt, fill=black!3,
      font=\small, text=black!85, anchor=north west, align=center, inner sep=6pt]
   at (11.5,{\yLg+0.34})
   {total loss\\[2pt] $\displaystyle \mathcal{L}_{\mathrm{aug}}=\mathcal{L}_{\mathrm{NTP}}+\lambda\,\mathcal{L}_{\mathrm{QA}}$};

\draw[black!15, line width=0.5pt] (-1.7,-5.58) -- (15.7,-5.58);

\end{tikzpicture}}
\captionsetup{font=footnotesize}
\caption{\textbf{Interleaved Study data augmentation.}
\textbf{(a)}~A document $\mathcal{C}=(x_1,\dots,x_L)$ is split into $K=L/\ell$ chunks of size $\ell$. For each $i$, the teacher $\pi_t$ samples $\qitem{i}\sim\pi_t(\cdot\mid x_{1:i\ell}\oplus p_{\mathcal{Q}})$ then $\aitem{i}\sim\pi_t(\cdot\mid x_{1:i\ell}\oplus \qitem{i})$, each conditioned on the \emph{entire} prefix $x_{1:i\ell}$ (encouraging long-range retention). The $K$ generations are independent ($\pi_t$ never sees other $(\qitem{j},\aitem{j})$), hence parallelizable.
\textbf{(b)}~The QA pairs are interleaved back into the document to form $\widetilde{\mathcal{C}}$, truncated to length $L$. Tokens follow three regimes---original $x\!\to\!\mathcal{L}_{\mathrm{NTP}}$, answer $\aobj\!\to\!\lambda\mathcal{L}_{\mathrm{QA}}$, and question $\qobj$ masked out (context only)---with objective $\mathcal{L}_{\mathrm{aug}}=\mathcal{L}_{\mathrm{NTP}}+\lambda\mathcal{L}_{\mathrm{QA}}$.}
\label{fig:interleaved_study}
\end{figure}
\endgroup

%% file: sections/methods.tex
\section{Experiment Setups and Data Synthesis Pipeline}\label{sec:methods}

\subsection{Experiment Setups}

We apply the proposed training data synthesis pipeline to two long-context training scenarios:
{\bf (i)} adapting SSM-FA models to even more efficient SSM-SWA variants, and {\bf (ii)} the long-context extension for hybrid base model.
We introduce the basic setups as follows, while all the experiment details and results are in Section~\ref{sec:exp_details_results}.

\subsubsection{Experiment 1: Adapting SSM-FA to SSM-SWA}
We apply our idea to adapting an existing SSM-FA hybrid model, Qwen-3.5 series \citep{qwen2026qwen35collection}, to even more efficient architechtures.
Specifically, Qwen3.5 series are hybrid models with an $3:1$ interleave of Gated DeltaNet layers and FA layers.
We further sparsify the softmax attention of Qwen3.5 by transforming a subset of its FA layers into SWA layers, resulting in new models Qwen3.5-SWA with improved decoding throughput and memory consumption.
Nevertheless, the efficiency of Qwen3.5-SWA comes with a cost: the long-context performance of Qwen3.5-SWA collapses at long contexts, because now the sliding-window attention can not retrieve information $w$ tokens ago within the same layer.
This efficiency--capability comparison is summarized in Table~\ref{tab:qwen35_swa_comparison}.
To recover the long-context capability of Qwen3.5-SWA, our approach is to perform a long-context adaptation fine-tuning stage \citep{yu2025swaa,team2026minicpm, pan2026spikingbrain2}.

\begin{wraptable}{r}{0.55\textwidth}
\vspace{-1.5em}
\centering
\footnotesize
\setlength{\tabcolsep}{2pt}
\renewcommand{\arraystretch}{1.12}
\caption[Comparison of Qwen3.5 and Qwen3.5-SWA before adaptation fine-tuning.]{Comparison of Qwen3.5 (FA*8) and Qwen3.5-SWA (FA*2) (\emph{before} the adaptation fine-tuning stage)\protect\footnotemark.}
\label{tab:qwen35_swa_comparison}
\begin{tabularx}{\linewidth}{@{}>{\raggedright\arraybackslash}p{0.235\linewidth}>{\hsize=1.12\hsize\centering\arraybackslash}X>{\hsize=1.04\hsize\centering\arraybackslash}X>{\hsize=1.04\hsize\centering\arraybackslash}X>{\hsize=0.80\hsize\centering\arraybackslash}X@{}}
\toprule
Model & \mbox{Throughput~$\uparrow$} & \mbox{Memory~$\downarrow$} & \mbox{Max. batch~$\uparrow$} & \mbox{RULER~$\uparrow$} \\
& (tok/s) & (GiB/seq) & ($1\times$H100) & $\leq$64K \\
\midrule
Qwen3.5-4B & 968 & 2.05 & 27 & \textbf{96.1} \\
\mbox{Qwen3.5-4B-SWA} & \mbox{\textbf{1,774} (1.8$\times$)} & \mbox{\textbf{0.64} (3.2$\times$)} & \mbox{\textbf{68} (2.5$\times$)} & 52.7 \\
\bottomrule
\end{tabularx}
\vspace{-1.0em}
\end{wraptable}
\footnotetext{Efficiency is evaluated at 64K on one H100: throughput is steady-state decoding at batch 16, memory is analytic per-sequence cached state in GiB, and maximum batch is allocator-reported concurrent-request capacity. Parentheses report throughput and capacity gains or memory reduction factors. RULER$\leq$64K averages RULER@$\{4,8,16,32,64\}$K. See Appendix~\ref{sec:appendix-inference-efficiency} for the setup and full results.}

To this end, we adopt the ProLong dataset \citep{gao2025train} as our baseline fine-tuning adaptation data.
We compare the long-context capability of Qwen3.5-SWA trained on the original dataset and on LDIS-augmented data with loss \eqref{eq:loss}.
The comparison is in a token controlled manner, meaning that we keep the same budget of tokens for training, and study the resulting long-context performance and scaling properties.

We use Qwen3.5-\{0.8, 2, 4\}B\footnote{\href{https://huggingface.co/Qwen/Qwen3.5-4B}{https://huggingface.co/Qwen/Qwen3.5-4B}} as the student model $\pi_s$.
For the teacher model $\pi_t$, we ablate (i) the original Qwen3.5-4B, and (ii) a closed source model GPT-5-Nano\footnote{\href{https://developers.openai.com/api/docs/models/gpt-5-nano}{https://developers.openai.com/api/docs/models/gpt-5-nano}}.
The fine-tuning adaptaion process is divided into two consecutive stages: a 64K stage and a 256K stage. The 64K stage uses the ProLong@64K split\footnote{\href{https://huggingface.co/datasets/princeton-nlp/ProLong-data-64K}{https://huggingface.co/datasets/princeton-nlp/ProLong-data-64K}}, and the 256K stage truncates the ProLong@512K split\footnote{\href{https://huggingface.co/datasets/princeton-nlp/ProLong-data-512K}{https://huggingface.co/datasets/princeton-nlp/ProLong-data-512K}} into 256K.
We set the second stage to a 256K context length mainly due to that the context window of Qwen3.5 is 256K and we include it as the teacher.

\subsubsection{Experiment 2: Long-Context Extension of Hybrid Base Model}

Our second application concerns the length extension stage in LLM training.
We take Nemotron-H-4B-Base-8K\footnote{\href{https://huggingface.co/nvidia/Nemotron-H-4B-Base-8K}{https://huggingface.co/nvidia/Nemotron-H-4B-Base-8K}} (Nemotron-H for abbreviation) as the base model.
It is a hybrid model interleaving 4 FA layers, 24 Mamba-2 layers, and 24 FFN layers following a specific pattern \citep{nvidia2025nemotronhfamilyaccurateefficient}, without positional embedding (NoPE).

The student model $\pi_s$ is the base model, which has context length 8K and we aim to extend to 64K via continual pretraining.
We use ProLong@64K as the continual pre-training dataset, after which we adopt UltraChat\footnote{\href{https://huggingface.co/datasets/HuggingFaceH4/ultrachat_200k}{https://huggingface.co/datasets/HuggingFaceH4/ultrachat\_200k}} \citep{ding2023enhancing} for instruction-tuning stage, and we ablate the continual pre-training data using our augmentation in a token budget controlled manner.
For the teacher model $\pi_t$, we ablate three models: (i) Nemotron-Nano-4B\footnote{\href{https://huggingface.co/blog/nvidia/nemotron-3-nano-4b}{https://huggingface.co/blog/nvidia/nemotron-3-nano-4b}}, (ii) GPT-5-Nano, and (iii) the instruction model trained without our data augmentation.
For the teacher (iii), \emph{no} externel teacher model is used, which genuinely tests whether this data synthesis pipeline can \emph{self-improve} model training.
We illustrate this self-improvement loop for teacher (iii) in Figure~\ref{fig:self_improvement_loop}.

\subsection{LDIS Pipeline in Practice}\label{sec:ldis-pipeline-practice}
We instantiate the Interleaved Study construction from Section~\ref{sec:interleaved_study} on ProLong \citep{gao2025train}.
We provide additional details on the ProLong corpus and its role in our experiments in Appendix~\ref{sec:appendix-prolong}.
Figure~\ref{fig:data_pipeline} summarizes the LDIS pipeline in practice.

\paragraph{Stage 1: Raw documents to packed long-context sequences.}
We start from the original ProLong corpus,
and pack it to fixed-length rows of length $L$ with right padding.
Each raw pack stores four columns: \textcolor{nvgreen}{\texttt{input\_ids}}, \textcolor{nvgreen}{\texttt{labels}}, \textcolor{nvgreen}{\texttt{attention\_mask}}, and \textcolor{nvgreen}{\texttt{position\_ids}}.
Here \textcolor{nvgreen}{\texttt{attention\_mask}}
and \textcolor{nvgreen}{\text{position\_ids}} are later used to produce cross-document attention mask during training, following the recipe in \cite{gao2025train}.
The raw packs store \textcolor{nvgreen}{\texttt{labels}} equal to \textcolor{nvgreen}{\texttt{input\_ids}} at non-padding positions, with padding labels set to $-100$.

\input{figures/data_pipeline}

\paragraph{Stage 2: Batch prefix-grounded QA generation.}
As we have described in Section~\ref{sec:interleaved_study}, we augment a \emph{subset} $\mathcal{D}_{\mathrm{studied}}$ of the packed rows with synthesized QA.
Specifically, our final recipe augments the rows of the single-document domains in ProLong: \textcolor{nvgreen}{\texttt{book}}, \textcolor{nvgreen}{\texttt{textbooks}}, and \textcolor{nvgreen}{\texttt{thestackv1\_concat\_by\_repo}}.
These three domains feature native long-context corpus (up to 512K).
We find them more suitable for our augmentation method than the other domains  that concatentate multiple short documents.
Rows with concatenated short documents are much more prone to hallucination when teacher generates QA pairs.
See ablations in Section~\ref{sec:exp_details_results}.

We split each row $\mathcal{C}\in\mathcal{D}_{\mathrm{studied}}$ into $K=L/\ell$ chunks of length $\ell$ and construct the causal prefix $x_{1:i\ell}$ for the $i$-th insertion point.
Then $\pi_t$ generates QAs pairs conditioning on $x_{1:i\ell}$, $p_{\mathcal{Q}}$ following \eqref{eq:q_generation} and \eqref{eq:a_generation}.
For every $(\mathcal{C},i)$, the seed prompt $p_\mathcal{Q}$ is randomly sampled from a pool.
We generate $m=4$ QA pairs for each $(\mathcal{C},i)$.
We present the full seed-prompt pool in Appendix~\ref{sec:appendix-seed-prompts} and give three examples in Figure~\ref{fig:seed_prompt_examples}.
\input{figures/seed_prompt_examples}

\paragraph{Stage 3: Quality filtering and QA insertion.}
The synthesized QA is often very noisy, so we use both prompt-level and assembly-time safeguards.
Firstly, the prompt-level safeguards take place in \textbf{Stage 2}:
the prompts explicitly avoid meta-references such as ``the above text'', and forbid fabricated position labels unless the label appears verbatim in the source.
We give the prompt details in Figure~\ref{fig:seed_prompt_examples}.
Secondly, after the QA generation, we use a rule-based filter to reject candidates whenever they introduce unidentifiable position labels, leak answer into the question, give a refusal-style answer, or substantially duplicate a previous answer in the same row.
The rejected pairs are  omitted.
In the end, we \emph{optionally} ask a document-grounded LLM to judge whether each of remaining QAs is supported by the source prefix, and keep at most one eligible QA per insertion slot.

After filtering, the remaining QA pairs are inserted, producing a new row $\widetilde{\mathcal{C}}$ of length $L$.
For adapted Qwen model, the inserted QA uses the Qwen ChatML format; for Nemotron base model whose chat template
is not trained, we adopt a natural \texttt{Question:/Answer:} format.
We also extend the original data columns with \textcolor{nvgreen}{\texttt{loss\_mask}}, \textcolor{nvgreen}{\texttt{distill\_positions}}, \textcolor{nvgreen}{\texttt{distill\_target\_ids}}, and \textcolor{nvgreen}{\texttt{distill\_target\_logprobs}}.
Here \textcolor{nvgreen}{\texttt{loss\_mask}} and \textcolor{nvgreen}{\texttt{distill\_positions}} identify answer-token positions.

\paragraph{Stage 4: Blending and consumption.}
The final training set keeps the same weighted blend of all the domains as the original ProLong.
To keep the data schema uniform, rows unaugmented, i.e., $\mathcal{C}\in\mathcal{D}_{\mathrm{un}}$ receive zero-filled distillation columns, with \textcolor{nvgreen}{\texttt{distill\_positions}}$=-1$, so they contribute only to $\mathcal{L}_{\mathrm{NTP}}$.
For augmented rows, the collater masks the QA tokens from the next-token-prediction labels, while keeping the tokens visible in the input sequence.
Thus question tokens are never directly supervised, and answer tokens are supervised only through $\mathcal{L}_{\mathrm{QA}}$.
This implements the intended separation between $\mathcal{L}_{\mathrm{NTP}}$ and $\mathcal{L}_{\mathrm{QA}}$ in the actual training batch.

%% file: figures/data_pipeline.tex
\begingroup
\begin{figure}[!t]
\centering
\definecolor{nvgreen}{HTML}{345A51}
\definecolor{qC}{HTML}{7E8A45}
\definecolor{aC}{HTML}{AA6D39}
\definecolor{docink}{HTML}{1F1E1B}
\colorlet{ofill}{nvgreen!10}
\colorlet{qfill}{qC!14}
\colorlet{afill}{aC!16}
\resizebox{\textwidth}{!}{\begin{tikzpicture}[
  font=\sffamily,
  >={Stealth[length=2.8mm]},
  stage/.style={draw=black!45, line width=0.8pt, rounded corners=4pt,
                fill=black!3, minimum width=44mm, minimum height=21mm,
                inner sep=0pt},
  stagetitle/.style={font=\small\bfseries, text=black!88, align=center, text width=37mm},
  stagebody/.style={font=\footnotesize, text=black, align=center, text width=37mm},
  flow/.style={->, nvgreen!80, line width=1.8pt},
  sub/.style={font=\footnotesize, text=black!60, align=center, text width=37mm},
  seg/.style={draw=black!25, line width=0.6pt, rounded corners=1.5pt,
                minimum height=6mm, inner sep=1pt, font=\footnotesize},
]

\def\dx{5.35}

\node[stage] (s1) at (0*\dx,0) {};
\node[stage] (s2) at (1*\dx,0) {};
\node[stage] (s3) at (2*\dx,0) {};
\node[stage] (s4) at (3*\dx,0) {};

\node[stagetitle] at ($(s1.north)+(0,-4.0mm)$) {Pack ProLong rows};
\node[stagetitle] at ($(s2.north)+(0,-4.0mm)$) {Batch QA generation};
\node[stagetitle] at ($(s3.north)+(0,-4.0mm)$) {Filter \& insert QA};
\node[stagetitle] at ($(s4.north)+(0,-4.0mm)$) {Blend \& collate};

\node[stagebody] at ($(s1.north)+(0,-12.4mm)$) {tokenize; greedy pack\\ to length $L$; right-pad};
\node[stagebody] at ($(s2.north)+(0,-12.4mm)$) {selected single-document\\ domains; $m=4$\\ candidates per slot};
\node[stagebody] at ($(s3.north)+(0,-12.4mm)$) {rule filter; optional\\ grounded judge; insert\\ at chunk boundaries};
\node[stagebody] at ($(s4.north)+(0,-12.4mm)$) {original domain weights;\\ uniform schema;\\ answer-only QA loss};

\draw[flow] (s1) -- (s2);
\draw[flow] (s2) -- (s3);
\draw[flow] (s3) -- (s4);

\node[sub, anchor=south] at (0*\dx,-1.55) {packed row};
\node[seg, fill=nvgreen!30, text=docink, minimum width=10mm, anchor=west] at (0*\dx-1.35,-2.15) {doc$_1$};
\node[seg, fill=nvgreen!16, text=docink, minimum width=8mm,  anchor=west] at (0*\dx-0.30,-2.15) {doc$_2$};
\node[seg, fill=nvgreen!36, text=docink, minimum width=8mm,  anchor=west] at (0*\dx+0.55,-2.15) {doc$_3$};
\node[seg, fill=black!6, text=black!45, minimum width=7mm,  anchor=west] at (0*\dx+1.40,-2.15) {pad};
\node[sub, anchor=north, text width=43mm] at (0*\dx,-2.55)
  {\texttt{input\_ids}, \texttt{labels},\\ \texttt{attention\_mask}, \texttt{position\_ids}};

\node[sub, anchor=south, text width=43mm] at (1*\dx,-1.55)
  {one insertion slot in a studied row};
\node[seg, draw=docink!55, fill=ofill, text=docink, minimum width=13mm] (qaInput) at (1*\dx-1.35,-2.15) {$x_{1:i\ell},p_{\mathcal Q}$};
\node[draw=black!45, fill=black!4, rounded corners=2pt, minimum height=6mm, minimum width=7mm,
      font=\footnotesize, text=black!75] (qaTeacher) at (1*\dx+0.20,-2.15) {$\pi_t$};
\node[seg, draw=qC!55, fill=qfill, text=qC, minimum width=11mm] (qaPairs) at (1*\dx+1.65,-2.15) {QA pairs};
\draw[->, nvgreen!70, line width=0.6pt] (qaInput.east) -- (qaTeacher.west);
\draw[->, nvgreen!70, line width=0.6pt] (qaTeacher.east) -- (qaPairs.west);
\node[sub, anchor=north, text width=42mm] at (1*\dx,-2.55)
  {teacher conditions only on the growing causal prefix};

\node[sub, anchor=south, text width=43mm] at (2*\dx,-1.55)
  {keep $\leq 1$ supported QA per slot};
\foreach \k/\lab/\col/\fl in {
   0/{$x_1$}/docink/ofill, 1/{$q_1$}/qC/qfill, 2/{$a_1$}/aC/afill,
   3/{$x_2$}/docink/ofill, 4/{$q_2$}/qC/qfill, 5/{$a_2$}/aC/afill}{
  \node[seg, draw=\col!55, fill=\fl, text=\col, minimum width=6mm]
        at (2*\dx-1.75+\k*0.70,-2.15) {\lab};
}
\node[sub, anchor=north, text width=46mm] at (2*\dx,-2.55)
  {reject bad labels, preambles, leaks/refusals, duplicates; add \texttt{loss\_mask} and distillation columns};

\node[draw=black!45, rounded corners=3pt, fill=black!3, font=\footnotesize,
      align=center, anchor=north, inner sep=6pt, text width=46mm] at (3*\dx,-1.55)
  {$\mathcal{L}_{\mathrm{aug}}=\mathcal{L}_{\mathrm{NTP}}+\lambda\,\mathcal{L}_{\mathrm{QA}}$\\[2pt]
   unaugmented rows use zero-filled distillation columns\\[1pt]
   NTP on documents; QA loss on answers};

\end{tikzpicture}}
\captionsetup{font=footnotesize}
\caption{\textbf{Practical ProLong data-synthesis pipeline.}
We first tokenize and greedily pack ProLong documents into length-$L$ rows with \texttt{input\_ids}, \texttt{labels}, \texttt{attention\_mask}, and \texttt{position\_ids}; the mask and positions are later used to construct the cross-document attention mask.
Only the selected single-document domains $\mathcal{D}_{\mathrm{studied}}$ are sent to LDIS QA generation.
For each insertion slot, the teacher $\pi_t$ conditions on the growing causal prefix $x_{1:i\ell}$ and a sampled seed prompt $p_{\mathcal Q}$ to produce $m=4$ candidate QA pairs.
Rule-based filters and an optional document-grounded judge keep at most one supported QA per slot, which is inserted at the corresponding chunk boundary.
The assembled row adds \texttt{loss\_mask} and distillation columns, while unaugmented rows receive zero-filled distillation columns so that the final weighted ProLong blend has a uniform schema.
At collation time, question tokens are masked out of next-token prediction, answer tokens contribute to $\mathcal{L}_{\mathrm{QA}}$, and the student $\pi_s$ is trained with $\mathcal{L}_{\mathrm{aug}}$ in \eqref{eq:loss}.}
\label{fig:data_pipeline}
\end{figure}
\endgroup

%% file: figures/seed_prompt_examples.tex
\begingroup
\begin{figure}[!t]
\centering
\definecolor{nvgreen}{HTML}{7E8A45}
\definecolor{qC}{HTML}{7E8A45}
\definecolor{aC}{HTML}{AA6D39}
\definecolor{docink}{HTML}{1F1E1B}
\definecolor{ruleC}{HTML}{AA6D39}
\newlength{\seedpromptboxwidth}
\setlength{\seedpromptboxwidth}{\dimexpr\linewidth-12pt\relax}
\newcommand{\seedrule}[1]{\\[-1pt]\hspace*{0.8em}{\color{black!55}--}~#1}
\begin{tikzpicture}[
  font=\sffamily,
  every node/.style={transform shape},
  prompt/.style={draw=black!45, line width=0.7pt, rounded corners=4pt,
                 fill=black!3, align=left, text width=\seedpromptboxwidth,
                 inner sep=5pt, font=\scriptsize},
  rules/.style={draw=ruleC!65, line width=0.7pt, rounded corners=4pt,
                fill=ruleC!8, align=left, text width=\seedpromptboxwidth,
                inner sep=5pt, font=\scriptsize},
]

\node[prompt] (p1) {
  {\scriptsize\bfseries\color{nvgreen}LONG-DISTANCE SINGLE-FACT RECALL}\\[-1pt]
  \textbf{Seed prompt.}
  Scan the WHOLE text above, from its very beginning to its end, and pick ONE specific factual detail (a name, date, number, identifier, equation, code symbol, place, or technical term) that was introduced EARLY ON and is easy to overlook. Write a single question whose answer is that detail. Prefer a fact stated long before the end of the text rather than something near the end.\\[2pt]
  \textbf{IMPORTANT output rules:} appended below.
};

\node[prompt, below=2.8mm of p1] (p2) {
  {\scriptsize\bfseries\color{nvgreen}MULTI-HOP ACROSS DISTANT PARTS}\\[-1pt]
  \textbf{Seed prompt.}
  Find TWO related facts that appear in DIFFERENT, well-separated parts of the text above (ideally one early and one later). Write a single question that can only be answered by combining both facts---a two-hop question. Name the entities involved so the question stands on its own. Example shape: 'Who \textless{}relation-from-fact-1\textgreater{} the \textless{}thing\textgreater{} that \textless{}property-from-fact-2\textgreater{}?'\\[2pt]
  \textbf{IMPORTANT output rules:} appended below.
};

\node[prompt, below=2.8mm of p2] (p3) {
  {\scriptsize\bfseries\color{nvgreen}STATE TRACKING}\\[-1pt]
  \textbf{Seed prompt.}
  Find a quantity, status, score, balance, position, or assignment in the text above that CHANGES or is UPDATED more than once as the text progresses. Write a single question asking for its FINAL or current value (or who/what holds it now), such that answering correctly requires following the updates across the whole text. Name the entity being tracked.\\[2pt]
  \textbf{IMPORTANT output rules:} appended below.
};

\node[rules, below=2.8mm of p3] (rulebox) {
  {\scriptsize\bfseries\color{ruleC}IMPORTANT output rules:}
  \seedrule{The question must be a standalone natural-language question that stands alone OUTSIDE the document.}
  \seedrule{The question must NOT mention or reference 'chunk', 'section number', 'passage', 'the document', 'the text above', 'recently read', 'earlier in the text', 'later in the text', or any similar meta-phrase about the surrounding text or about how it was presented.}
  \seedrule{You MAY connect facts that are far apart, but always identify each fact by the NAMES of the people, places, terms, equations, code symbols, or events involved---never by where it sits in the text.}
  \seedrule{If you mention any chapter / section / part / figure / table label (e.g. 'Chapter 5', 'Section 3.2', 'Part II', 'Figure 4'), that EXACT label MUST already appear verbatim in the text above. Otherwise refer to the content by NAMES of characters, places, terms, equations, or events.}
  \seedrule{Refer to people, places, terms, and concepts by their NAMES from the text, not by their position in the text.}
  \seedrule{Output the question only---no preamble (no 'Based on the text...', no '**Item:**', no 'Question:'), no quotation, no labels.}
};

\end{tikzpicture}
\captionsetup{font=footnotesize}
\caption{\textbf{ Seed prompt examples.}
We show three seed prompts for LDIS QA generation.
The shared output-rule tail is shown once in the bottom box and is appended to each seed prompt in the implementation.}
\label{fig:seed_prompt_examples}
\end{figure}
\endgroup

%% file: sections/experiments.tex
\section{Experiment Details and Results}\label{sec:exp_details_results}

We now present the training and evaluation details, followed by the main experiment results.
Ablation studies are presented in Section~\ref{sec:ablation}.
We present the two applications separately in Sections~\ref{sec:qwen} and \ref{sec:nemotron}.
Before that, we introduce the evaluation benchmarks.
Our main focus is the long-context capability benchmarks, while we also report standard capability benchmark results.

\paragraph{Evaluation Benchmarks.}
For the long-context evaluation, we use RULER \citep{hsieh2024ruler}, HELMET \citep{yen2024helmet}, MRCR-2~\citep{openai2025mrcr}, LongBench v2 \citep{bai2024longbenchv2}, and AA-LCR \citep{artificialanalysis2025lcr}.
RULER probes controllable synthetic retrieval, multi-hop tracing, and aggregation at different sequence lengths \citep{hsieh2024ruler}.
HELMET complements these stress tests with more application-centric questions \citep{yen2024helmet}.
MRCR is a multi-round co-reference resolution task in which models must retrieve the response to a specified occurrence of a repeated request in a long dialogue~\citep{vodrahalli2024michelangelo}.
We report results on the two-needle subset of OpenAI MRCR (MRCR-2).
LongBench v2 evaluates realistic long-context understanding and reasoning across different setups \citep{bai2024longbenchv2}.
Finally, we include AA-LCR, the Artificial Analysis Long Context Reasoning benchmark, as a difficult long-context reasoning evaluation \citep{artificialanalysis2025lcr}.
For standard capability evaluation, we use MMLU-Redux~\citep{gema2024donewithmmlu}, MMLU-Pro~\citep{wang2024mmluprorobustchallengingmultitask}, GPQA-Diamond~\citep{rein2023gpqa}, SuperGPQA~\citep{mapteam2025supergpqa}, IFEval~\citep{zhou2023instruction}, IFBench~\citep{pyatkin2025generalizing}, and MultiChallenge~\citep{deshpande2025multichallenge}.

\subsection{Experiment 1: Adapting SSM-FA to SSM-SWA}\label{sec:qwen}

\begin{wraptable}{r}{0.4\textwidth}
\vspace{-2.0em}
\centering
\footnotesize
\setlength{\tabcolsep}{2pt}
\renewcommand{\arraystretch}{1.03}
\caption{Qwen3.5-4B-SWA adapt recipe.}
\vspace{-0.5em}
\label{tab:qwen_swa_stage_recipe}
\begin{tabularx}{\linewidth}{@{}>{\raggedright\arraybackslash}p{0.38\linewidth}>{\centering\arraybackslash}p{0.3\linewidth}>{\centering\arraybackslash}p{0.3\linewidth}@{}}
\toprule
& \textbf{Stage 1} & \textbf{Stage 2} \\
\midrule
Context length $L$ & 64K & 256K \\
Training budget $N$ & 7B & 7B \\
QA chunk size $\ell$ & 4K & 8K \\
QA-loss weight $\lambda$ & 0.5 & 0.5 \\
Optimizer & AdamW & AdamW \\
Learning rate $\eta$ & 3e-5 (cosine) & 2e-5 (cosine) \\
Batch size $B$ & 4M & 8M \\
Parallelism & DP=32 & DP=8, CP=4 \\
\bottomrule
\end{tabularx}
\vspace{-1.0em}
\end{wraptable}
Our main experiment adapts Qwen3.5-4B to Qwen3.5-4B-SWA.
Our training is based on the distributed training framework \texttt{AutoModel}\footnote{\href{https://github.com/nvidia-nemo/automodel}{https://github.com/nvidia-nemo/automodel}}.
The two-stage training recipe is summarized in Table~\ref{tab:qwen_swa_stage_recipe}.
The first stage restores long-context behavior at 64K, and the second stage continues
the adaptation to 256K.
Both stages use cross document masking for multiple document rows in the data, following the recipe from \cite{gao2025train}.
Specifically, the 256K stage features an implementation of cross-document masking for the Gated DeltaNet  under context parallelism.
We control the token budget to compare different data recipes.

In our experiment, we adapt two variants of Qwen3.5-4B-SWA, one with two FA layers kept (Qwen3.5-4B-SWA-2FA), and another one with three FA layers kept (Qwen3.5-4B-SWA-3FA). We find that retaining a small number of FA layers helps preserve the model's original long-context behavior while still providing the efficiency benefits of SWA layers.
We select the retained FA layers using the layer-placement screening in Appendix~\ref{sec:appendix-fa-selection}.
Based on the ablation study, we keep layers $\{15,27\}$ for Qwen3.5-4B-SWA-2FA and layers $\{11,19,27\}$ for Qwen3.5-4B-SWA-3FA.
We set the SWA window size to 4K for both variants in our main experiments.

\begin{table}[!t]
\centering
\small
\setlength{\tabcolsep}{0.9pt}
\renewcommand{\arraystretch}{0.82}
\caption{64K evaluation of Qwen3.5-4B-SWA. In Tables~\ref{tab:qwen_swa_64k_results} and~\ref{tab:qwen_swa_256k_results}, \textbf{bold} and \underline{underlining} mark the best and second-best trained scores within each architecture across the stages shown. Ties share the same mark. Green highlights the best five-benchmark average, which uses RULER at the longest evaluation length.}
\label{tab:qwen_swa_64k_results}
\begin{tabularx}{\linewidth}{@{}>{\raggedright\arraybackslash}p{0.3275\linewidth}>{\centering\arraybackslash}p{0.09\linewidth}*{7}{>{\centering\arraybackslash}X}@{}}
\toprule
\textbf{Model / Recipe} & \textbf{Stage} & \makecell{RULER\\@32K} & \makecell{RULER\\@64K} & \makecell{HELMET\\@64K} & \makecell{MRCR-2\\@64K} & \makecell{LB-V2-S\\(64K)} & AA-LCR & Avg. \\
\midrule
\multicolumn{9}{@{}l}{\textbf{References \& Related Models}} \\
Qwen3.5-4B~\tablecitep{qwen2026qwen35collection} & N/A & 96.3 & 95.9 & 57.2 & 81.0 & 48.9 & 38.0 & 64.2 \\
SpB2.0-5B~\tablecitep{pan2026spikingbrain2} & N/A & 50.9 & \textcolor{black!35}{--} & \textcolor{black!35}{--} & \textcolor{black!35}{--} & \textcolor{black!35}{--} & \textcolor{black!35}{--} & \textcolor{black!35}{--} \\
MiniCPM-Sala-9B~\tablecitep{team2026minicpm} & N/A & \textcolor{black!35}{--} & 92.7 & \textcolor{black!35}{--} & 22.3 & \textcolor{black!35}{--} & \textcolor{black!35}{--} & \textcolor{black!35}{--} \\
Llama-3-8B-ProLong~\tablecitep{gao2025train} & N/A & 89.3 & 83.2 & 50.3 & \textcolor{black!35}{--} & 31.7 & \textcolor{black!35}{--} & \textcolor{black!35}{--} \\
\midrule
\multicolumn{9}{@{}l}{\textbf{Qwen3.5-4B-SWA-2FA}} \\
Before adapt. & N/A & 33.0 & 22.1 & 9.5  & 27.5 & 21.9 & 7.2 & 17.6\\
\rowcolor{questionblue!2} & 64K & 75.8 & 60.7 & 26.8 & 32.8 & 33.6 & 20.5 & 34.9 \\
\rowcolor{questionblue!2}\multirow{-2}{=}{\hspace*{0.8em}ProLong} & 256K & 88.7 & 76.9 & \textbf{36.0} & 32.2 & 31.3 & 24.0 & 40.1 \\
\rowcolor{answerorange!2} & 64K & 89.9 & \underline{80.1} & 34.0 & \underline{33.8} & 39.6 & \underline{26.8} & \underline{42.9} \\
\rowcolor{answerorange!2}\multirow{-2}{=}{\hspace*{0.8em}ProLong-IS-GPT} & 256K & \underline{90.1} & \textbf{81.3} & \underline{34.8} & 33.7 & 34.4 & 24.2 & 41.7 \\
\rowcolor{nvgreen!2} & 64K & 89.1 & 74.8 & 34.5 & \textbf{34.3} & \underline{40.0} & 24.0 & 41.5 \\
\rowcolor{nvgreen!2}\multirow{-2}{=}{\hspace*{0.8em}ProLong-IS-Qwen} & 256K & \textbf{90.4} & 79.7 & 33.0 & 31.9 & \textbf{43.6} & \textbf{29.0} & \textbf{\textcolor{green!50!black}{43.4}} \\
\midrule
\multicolumn{9}{@{}l}{\textbf{Qwen3.5-4B-SWA-3FA}} \\
Before adapt. & N/A & 68.0 & 57.9 & 20.4 & 31.0 & 26.4 & 13.5 & 29.8 \\
\rowcolor{questionblue!2} & 64K & 89.7 & 77.2 & 32.9 & 40.5 & 41.4 & 22.8 & 43.0 \\
\rowcolor{questionblue!2}\multirow{-2}{=}{\hspace*{0.8em}ProLong} & 256K & 88.6 & 81.0 & 36.3 & 41.1 & 39.2 & \underline{25.8} & 44.7 \\
\rowcolor{answerorange!2} & 64K & 94.9 & \textbf{90.3} & \underline{38.2} & 42.2 & 39.4 & 20.8 & 46.2 \\
\rowcolor{answerorange!2}\multirow{-2}{=}{\hspace*{0.8em}ProLong-IS-GPT} & 256K & \underline{95.1} & 86.7 & 37.7 & \textbf{46.1} & 42.4 & 20.8 & 46.7 \\
\rowcolor{nvgreen!2} & 64K & 94.8 & 85.9 & \textbf{41.0} & \underline{42.3} & \underline{48.9} & 19.5 & \underline{47.5} \\
\rowcolor{nvgreen!2}\multirow{-2}{=}{\hspace*{0.8em}ProLong-IS-Qwen} & 256K & \textbf{95.7} & \underline{87.5} & 36.7 & 41.1 & \textbf{49.9} & \textbf{26.5} & \textbf{\textcolor{green!50!black}{48.3}} \\
\bottomrule
\end{tabularx}
\end{table}

\begin{table}[!t]
\centering
\small
\setlength{\tabcolsep}{0.9pt}
\renewcommand{\arraystretch}{0.82}
\caption{256K evaluation of Qwen3.5-4B-SWA. The five-benchmark average uses RULER@256K. Score highlighting follows Table~\ref{tab:qwen_swa_64k_results}.}
\label{tab:qwen_swa_256k_results}
\begin{tabularx}{\linewidth}{@{}>{\raggedright\arraybackslash}p{0.3275\linewidth}>{\centering\arraybackslash}p{0.09\linewidth}*{7}{>{\centering\arraybackslash}X}@{}}
\toprule
\textbf{Model / Recipe} & \textbf{Stage} & \makecell{RULER\\@128K} & \makecell{RULER\\@256K} & \makecell{HELMET\\@128K} & \makecell{MRCR-2\\@256K} & \makecell{LB-V2-M\\(256K)} & AA-LCR & Avg. \\
\midrule
\multicolumn{9}{@{}l}{\textbf{References \& Related Models}} \\
Qwen3.5-4B~\tablecitep{qwen2026qwen35collection} & N/A & 95.6 & 94.6 & 53.3 & 77.6 & 35.8 & 38.0 & 59.9 \\
MiniCPM-Sala-9B~\tablecitep{team2026minicpm} & N/A & 89.4 & \textcolor{black!35}{--} & \textcolor{black!35}{--} & \textcolor{black!35}{--} & \textcolor{black!35}{--} & \textcolor{black!35}{--} & \textcolor{black!35}{--} \\
Llama-3-8B-ProLong~\tablecitep{gao2025train} & N/A & 81.6 & \textcolor{black!35}{--} & 49.4 & \textcolor{black!35}{--} & 29.3 & \textcolor{black!35}{--} & \textcolor{black!35}{--} \\
\midrule
\multicolumn{9}{@{}l}{\textbf{Qwen3.5-4B-SWA-2FA}} \\
Before adapt. & N/A & 16.4 & 13.5 & 8.0 & 19.9 & 23.7 & 7.2 & 14.5 \\
\rowcolor{questionblue!2}\hspace*{0.8em}ProLong & 256K & \underline{64.9} & \underline{52.3} & \textbf{30.8} & \underline{26.1} & 27.0 & 24.0 & 32.0 \\
\rowcolor{answerorange!2}\hspace*{0.8em}ProLong-IS-GPT & 256K & \textbf{72.1} & \textbf{60.3} & \textbf{30.8} & \textbf{26.2} & \underline{29.3} & \underline{24.2} & \textbf{\textcolor{green!50!black}{34.2}} \\
\rowcolor{nvgreen!2}\hspace*{0.8em}ProLong-IS-Qwen & 256K & \underline{64.9} & 51.7 & \underline{29.4} & 25.9 & \textbf{33.5} & \textbf{29.0} & \underline{33.9} \\
\midrule
\multicolumn{9}{@{}l}{\textbf{Qwen3.5-4B-SWA-3FA}} \\
Before adapt. & N/A & 40.5 & 28.3 & 15.4 & 24.5 & 20.0 & 13.5 & 20.3 \\
\rowcolor{questionblue!2}\hspace*{0.8em}ProLong & 256K & 69.4 & 57.1 & 33.0 & \underline{36.3} & 22.3 & \underline{25.8} & 34.9 \\
\rowcolor{answerorange!2}\hspace*{0.8em}ProLong-IS-GPT & 256K & \textbf{81.4} & \textbf{67.5} & \textbf{35.3} & \textbf{40.0} & \underline{34.9} & 20.8 & \textbf{\textcolor{green!50!black}{39.7}} \\
\rowcolor{nvgreen!2}\hspace*{0.8em}ProLong-IS-Qwen & 256K & \underline{77.7} & \underline{62.7} & \underline{33.3} & 33.9 & \textbf{36.7} & \textbf{26.5} & \underline{38.6} \\
\bottomrule
\end{tabularx}
\end{table}

\paragraph{Main experiment results.}
See Tables~\ref{tab:qwen_swa_64k_results} and~\ref{tab:qwen_swa_256k_results} for 64K and 256K long-context benchmark evaluation results of Qwen3.5-4B-SWA adaptation.
We compare the following three data strategies: (i) original ProLong data; (ii) our QA augmented ProLong data with the original Qwen3.5-4B as teacher; (iii) QA augmented ProLong data with GPT-5-Nano as teacher.
We also compare the results with (i) original Qwen3.5-4B model as a reference, (ii) the Qwen3.5-4B-SWA model before adaptation fine-tuning; (iii) the reported results from SpikingBrain2.0 \citep{pan2026spikingbrain2}, MiniCPM-Sala \citep{team2026minicpm}, and Llama-3-8B-ProLong \citep{gao2025train} as additional references due to their similarities in architecture and adaptation recipe to our work.

Before adaptation, Qwen3.5-4B-SWA-2FA scores 22.1 on RULER@64K and 13.5 on RULER@256K.
Under matched token budgets, both LDIS recipes improve the five-benchmark average over ProLong at every reported combination of architecture, training stage, and evaluation length.
After 256K training, Qwen-generated QA gives the highest 64K-evaluation averages of 43.4 for 2FA and 48.3 for 3FA, exceeding ProLong by 3.3 and 3.6 points, respectively.
GPT-generated QA gives the highest 256K-evaluation averages, raising the 2FA score from 32.0 to 34.2 and the 3FA score from 34.9 to 39.7.
At this length, the GPT recipe scores higher than the Qwen recipe on RULER, HELMET, and MRCR-2, while the Qwen recipe leads on LongBench v2 and AA-LCR.

\begin{table}[t]
\centering
\small
\setlength{\tabcolsep}{0.9pt}
\renewcommand{\arraystretch}{0.82}
\caption{Standard capability benchmark evaluation for Qwen3.5-4B-SWA adaptation.}
\label{tab:qwen_swa_general_results}
\begin{tabularx}{\linewidth}{@{}>{\raggedright\arraybackslash}p{0.275\linewidth}>{\centering\arraybackslash}p{0.075\linewidth}*{10}{>{\centering\arraybackslash}X}@{}}
\toprule
\textbf{Model / Recipe} & \textbf{Stage} & \makecell{MMLU\\Redux} & \makecell{MMLU\\Pro} & \makecell{Super\\GPQA} & \makecell{GPQA\\Dia.} & \makecell{IF\\Eval} & \makecell{IF\\Bench} & \makecell{Multi\\Chal.} & \makecell{Know.\\Avg.} & \makecell{Instr.\\Avg.} & Avg. \\
\midrule
\multicolumn{12}{@{}l}{\textbf{Reference Model}} \\
Qwen3.5-4B~\tablecitep{qwen2026qwen35collection} & N/A & 84.4 & 69.2 & 36.7 & 42.4 & 82.3 & 33.0 & 40.6 & 58.2 & 52.0 & 55.5 \\
\midrule
\multicolumn{12}{@{}l}{\textbf{Qwen3.5-4B-SWA-2FA}} \\
\rowcolor{questionblue!2}\hspace*{0.8em}ProLong & 256K & \textbf{82.4} & \textbf{66.6} & 35.2 & \textbf{45.5} & 47.0 & \textbf{29.3} & 30.5 & \textbf{57.4} & 35.6 & \textbf{48.1} \\
\rowcolor{answerorange!2}\hspace*{0.8em}ProLong-IS-GPT & 256K & 82.0 & 65.8 & \textbf{35.6} & 40.4 & 47.5 & 23.0 & 25.6 & 56.0 & 32.0 & 45.7 \\
\rowcolor{nvgreen!2}\hspace*{0.8em}ProLong-IS-Qwen & 256K & 81.7 & 66.1 & 34.2 & 37.9 & \textbf{51.8} & 28.0 & \textbf{31.6} & 55.0 & \textbf{37.1} & 47.3 \\
\midrule
\multicolumn{12}{@{}l}{\textbf{Qwen3.5-4B-SWA-3FA}} \\
\rowcolor{questionblue!2}\hspace*{0.8em}ProLong & 256K & \textbf{82.6} & 66.8 & \textbf{36.0} & 39.4 & 47.0 & 25.3 & \textbf{29.7} & 56.2 & 34.0 & 46.7 \\
\rowcolor{answerorange!2}\hspace*{0.8em}ProLong-IS-GPT & 256K & 81.6 & \textbf{66.9} & 35.9 & \textbf{48.0} & 49.7 & 23.7 & 22.9 & \textbf{58.1} & 32.1 & 47.0 \\
\rowcolor{nvgreen!2}\hspace*{0.8em}ProLong-IS-Qwen & 256K & 81.9 & 66.4 & 35.8 & 36.4 & \textbf{51.4} & \textbf{31.3} & 27.1 & 55.1 & \textbf{36.6} & \textbf{47.2} \\
\bottomrule
\end{tabularx}
\end{table}

\paragraph{General capability results.}
Table~\ref{tab:qwen_swa_general_results} reports standard-capability scores after 256K adaptation. For 2FA, the overall average is 48.1 with ProLong, 45.7 with the GPT teacher, and 47.3 with the Qwen teacher. For 3FA, both LDIS recipes slightly improve on ProLong's 46.7, reaching 47.0 and 47.2, respectively.
The Qwen teacher also improves the instruction-following average over ProLong for both architectures.

\begin{figure}[h]
\centering
\caption{RULER across context lengths after the 64K (left two panels) and 256K (right two panels) adaptation stages. Within each stage, results are shown for the 2FA and 3FA variants.}
\vspace{-4mm}
\includegraphics[width=0.80\linewidth]{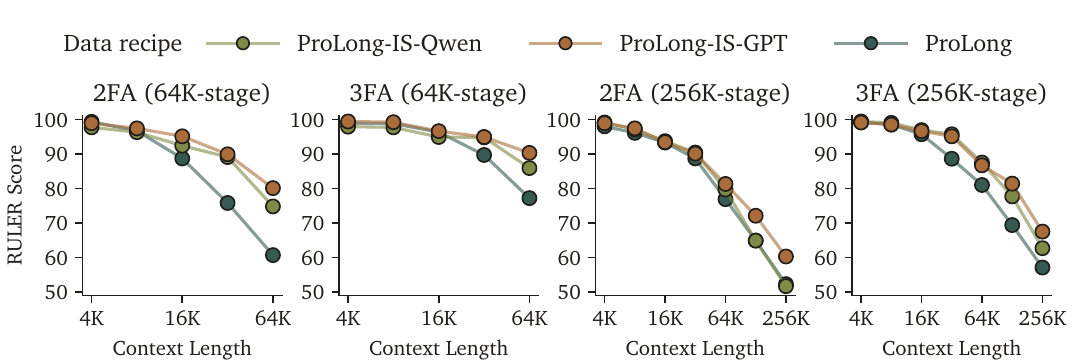}
\label{fig:qwen_ruler_context}
\vspace{-4mm}
\end{figure}

\paragraph{Analysis on RULER at different context lengths.}
Figure~\ref{fig:qwen_ruler_context} breaks down RULER performance by context length for the 64K- and 256K-stage checkpoints and for both the 2FA and 3FA variants.
At the 64K-stage checkpoint, ProLong-IS-GPT reaches 80.1 for 2FA and 90.3 for 3FA at RULER@64K, improving over ProLong by 19.4 and 13.1 points, respectively; ProLong-IS-Qwen also improves the corresponding scores to 74.8 and 85.9.
After 256K adaptation, the three recipes remain close through 16K but increasingly separate beyond 64K.
At 128K and 256K, ProLong-IS-GPT scores 72.1 and 60.3 for 2FA and 81.4 and 67.5 for 3FA. At 256K, these are gains of 8.0 and 10.4 points over ProLong.
At 256K, the Qwen-teacher recipe scores 51.7 on 2FA compared with 52.3 for ProLong. On 3FA, it improves the score from 57.1 to 62.7.

\begin{figure}[!h]
\centering
\caption{Model-size scaling of Qwen3.5-\{0.8B, 2B, 4B\}-SWA-2FA after the 64K adaptation stage. We compare the ProLong baseline with ProLong-IS-Qwen across the five long-context benchmarks.}
\label{fig:qwen_swa_scaling}
\vspace{-5mm}
\includegraphics[width=\linewidth]{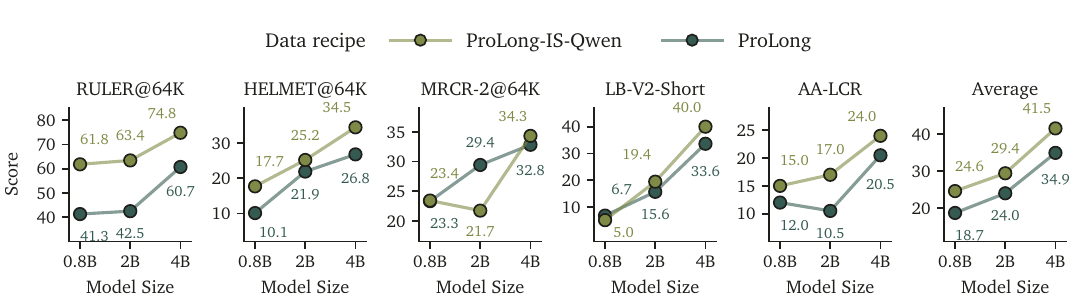}
\vspace{-8mm}
\end{figure}
\paragraph{Model size scaling.}
We next examine whether the benefit of LDIS persists across model sizes, see Figure~\ref{fig:qwen_swa_scaling}.
In addition to Qwen3.5-4B-SWA-2FA, we adapt Qwen3.5-0.8B-SWA-2FA and Qwen3.5-2B-SWA-2FA, with the retained FA layers selected by the same layer-ablation heuristic (Appendix~\ref{sec:appendix-fa-selection}).
For these two smaller variants, we perform the 64K adaptation stage with Qwen3.5-4B as the teacher, train the 0.8B model for 1.5B tokens and the 2B model for 4B tokens, and evaluate both models on the same 64K long-context benchmarks.
As shown in Figure~\ref{fig:qwen_swa_scaling}, ProLong-IS-Qwen consistently improves the average score over the ProLong baseline at all three scales.
The gains are most pronounced on RULER@64K, HELMET, and AA-LCR.
Meanwhile, some benchmarks such as LongBench v2 and AA-LCR show some metric-specific fluctuations, so the scaling trend is clearer in aggregate than on every individual benchmark.

\subsection{Experiment 2: Long-Context Extension of Hybrid Model}\label{sec:nemotron}

\begin{wraptable}{r}{0.4\textwidth}
\vspace{-1.4em}
\centering
\footnotesize
\setlength{\tabcolsep}{2pt}
\renewcommand{\arraystretch}{1.03}
\caption{Nemotron-H-4B CPT+SFT recipe.}
\vspace{-0.6em}
\label{tab:nemo_stage_recipe}
\begin{tabularx}{\linewidth}{@{}>{\raggedright\arraybackslash}p{0.38\linewidth}>{\centering\arraybackslash}p{0.3\linewidth}>{\centering\arraybackslash}p{0.3\linewidth}@{}}
\toprule
& \textbf{CPT Stage} & \textbf{SFT Stage} \\
\midrule
Context length $L$ & 64K & 64K \\
Training budget $N$ & 7B & 1B \\
QA chunk size $\ell$ & 4K & N/A \\
QA-loss weight $\lambda$ & 0.5 & N/A \\
Optimizer & AdamW & AdamW \\
Learning rate $\eta$ & 3e-5 (cosine) & 2e-5 (cosine) \\
Batch size $B$ & 4M & 1M \\
Parallelism & DP=32 & DP=8 \\
\bottomrule
\end{tabularx}
\vspace{-1.0em}
\end{wraptable}
In this experiment, we extend the context length of the hybrid model Nemotron-H-4B-Base from 8K to 64K, using \texttt{AutoModel} as our distirbuted training framework.
The training recipe is summarized in Table~\ref{tab:nemo_stage_recipe}. The continual pretraining stage endows the model with long-context capability at 64K, followed by a SFT stage for instruction following.
The SFT stage is for better evaluation of long-context benchmarks that requires instruction following.
Both stage use cross document/instance masking for packed data, as in Experiment 1.
We control the training token budget and compare different data recipes for the CPT stage.

\paragraph{Main experiment results.}
Table~\ref{tab:nemotron_64k_results} reports the long-context evaluation results after 64K continual pretraining and SFT.
We compare the original ProLong recipe with two LDIS variants that use Nemotron-Nano-4B and GPT-5-Nano as teachers under the same training budget.
Both LDIS recipes improve the aggregate long-context score over
ProLong: the average score increases from 31.7 to 34.8 with the GPT teacher and to 33.9 with the Nemotron teacher.
The two teachers yield complementary benchmark strengths.
ProLong-IS-GPT gives the best overall average and the strongest RULER, HELMET, and AA-LCR results, whereas ProLong-IS-Nemotron performs best on MRCR-2 and LongBench v2 Short.

\begin{table}[H]
\centering
\small
\setlength{\tabcolsep}{0.9pt}
\renewcommand{\arraystretch}{0.82}
\caption{Long-context benchmark evaluation (64K) for Nemotron-H-4B length extension after the SFT stage. }
\label{tab:nemotron_64k_results}
\begin{tabularx}{\linewidth}{@{}>{\raggedright\arraybackslash}p{0.2225\linewidth}>{\centering\arraybackslash}p{0.19\linewidth}*{7}{>{\centering\arraybackslash}X}@{}}
\toprule
\textbf{Model / Recipe} & \textbf{Stage} & \makecell{RULER\\@32K} & \makecell{RULER\\@64K} & \makecell{HELMET\\@64K} & \makecell{MRCR-2\\@64K} & \makecell{LB-V2-S\\(64K)} & AA-LCR & Avg. \\
\midrule
\multicolumn{9}{@{}l}{\textbf{Nemotron-H-4B-64K}} \\
\rowcolor{questionblue!2}\hspace*{0.8em}ProLong & 64K CPT + SFT & 79.2 & 71.4 & 32.5 & 19.7 & 31.7 & 3.0 & 31.7 \\
\rowcolor{answerorange!2}\hspace*{0.8em}ProLong-IS-GPT & 64K CPT + SFT & \textbf{88.3} & \textbf{79.1} & \textbf{33.1} & 21.4 & 29.4 & \textbf{11.0} & \textbf{34.8} \\
\rowcolor{nvgreen!2}\hspace*{0.8em}ProLong-IS-Nemotron & 64K CPT + SFT & 81.9 & 76.7 & 32.8 & \textbf{21.6} & \textbf{33.3} & 5.0 & 33.9 \\
\bottomrule
\end{tabularx}
\end{table}

\paragraph{General capability results.}
Table~\ref{tab:nemotron_general_results} reports the corresponding standard capability results.
ProLong-IS-GPT slightly improves both the knowledge and instruction-following averages over ProLong, raising the overall average from 30.7 to 31.4.
ProLong-IS-Nemotron increases the instruction-following average from 25.1 to 27.3, while its knowledge average decreases from 34.9 to 31.3, yielding an overall average of 29.6.

\begin{table}[!h]
\centering
\small
\setlength{\tabcolsep}{0.9pt}
\renewcommand{\arraystretch}{0.82}
\caption{Standard capability benchmark evaluation for Nemotron-H-4B length extension after the SFT stage.}
\label{tab:nemotron_general_results}
\begin{tabularx}{\linewidth}{@{}>{\raggedright\arraybackslash}p{0.21\linewidth}>{\centering\arraybackslash}p{0.16\linewidth}*{10}{>{\centering\arraybackslash}X}@{}}
\toprule
\textbf{Model / Recipe} & \textbf{Stage} & \makecell{MMLU\\Redux} & \makecell{MMLU\\Pro} & \makecell{Super\\GPQA} & \makecell{GPQA\\Dia.} & \makecell{IF\\Eval} & \makecell{IF\\Bench} & \makecell{Multi\\Chal.} & \makecell{Know.\\Avg.} & \makecell{Instr.\\Avg.} & Avg. \\
\midrule
\multicolumn{12}{@{}l}{\textbf{Nemotron-H-4B-64K}} \\
\rowcolor{questionblue!2}\hspace*{0.8em}ProLong & 64K CPT + SFT & 64.1 & 37.7 & \textbf{18.6} & 19.2 & 42.0 & 18.0 & 15.4 & 34.9 & 25.1 & 30.7 \\
\rowcolor{answerorange!2}\hspace*{0.8em}ProLong-IS-GPT & 64K CPT + SFT & \textbf{64.6} & \textbf{37.8} & \textbf{18.6} & \textbf{20.2} & \textbf{44.4} & 19.0 & 15.0 & \textbf{35.3} & 26.1 & \textbf{31.4} \\
\rowcolor{nvgreen!2}\hspace*{0.8em}ProLong-IS-Nemotron & 64K CPT + SFT & 61.2 & 33.8 & 18.1 & 12.1 & 42.9 & \textbf{21.3} & \textbf{17.7} & 31.3 & \textbf{27.3} & 29.6 \\
\bottomrule
\end{tabularx}
\end{table}

\paragraph{Analysis on RULER at different context lengths.}
\begin{wrapfigure}[12]{r}{0.32\linewidth}
\vspace{-0.25em}
\centering
\caption{RULER score by length.}
\label{fig:nemotron_ruler_context}
\vspace{-2mm}
\includegraphics[width=\linewidth]{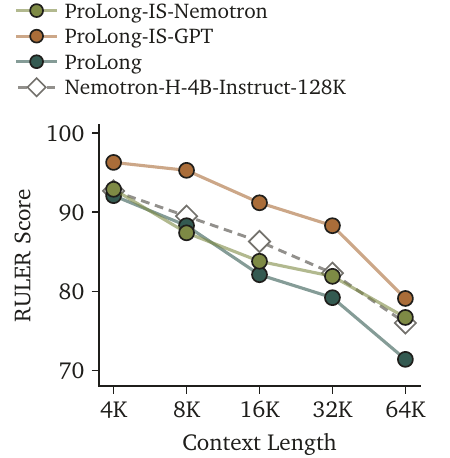}
\vspace{-7mm}
\end{wrapfigure}
Figure~\ref{fig:nemotron_ruler_context} presents the RULER result across five evaluation lengths and includes Nemotron-H-4B-Instruct-128K as a reference.
Nemotron-H-4B-Instruct-128K\footnote{\href{https://huggingface.co/nvidia/Nemotron-H-4B-Instruct-128K}{https://huggingface.co/nvidia/Nemotron-H-4B-Instruct-128K}} is the long-context instruction following model developed by the original Nemotron-H-4B work \citep{nvidia2025nemotronhfamilyaccurateefficient}.
From Figure~\ref{fig:nemotron_ruler_context}, we can see that
ProLong-IS-GPT yields the strongest curve at every length, reaching 88.3 at 32K and 79.1 at 64K, improvements of 9.1 and 7.7 points over ProLong, respectively.
The gain from ProLong-IS-Nemotron compared to ProLong becomes more pronounced near the 64K training horizon: it reaches 81.9 at 32K and 76.7 at 64K, improving over original ProLong by 2.7 and 5.3 points.
At 64K context length, the two LDIS variants also exceed the 76.0 score of Nemotron-H-4B-Instruct-128K by 3.1 and 0.7 points, respectively, showing competitiveness of the approach.

\begin{figure}[!h]
\centering
\captionsetup{skip=5pt}
\caption{Self-improvement through LDIS. The ProLong-trained model generates ProLong-IS-Self for a new student initialized from the same 8K base checkpoint.}
\label{fig:self_improvement_loop}
\resizebox{0.88\linewidth}{!}{\input{figures/self_improvement_loop.tex}}
\end{figure}
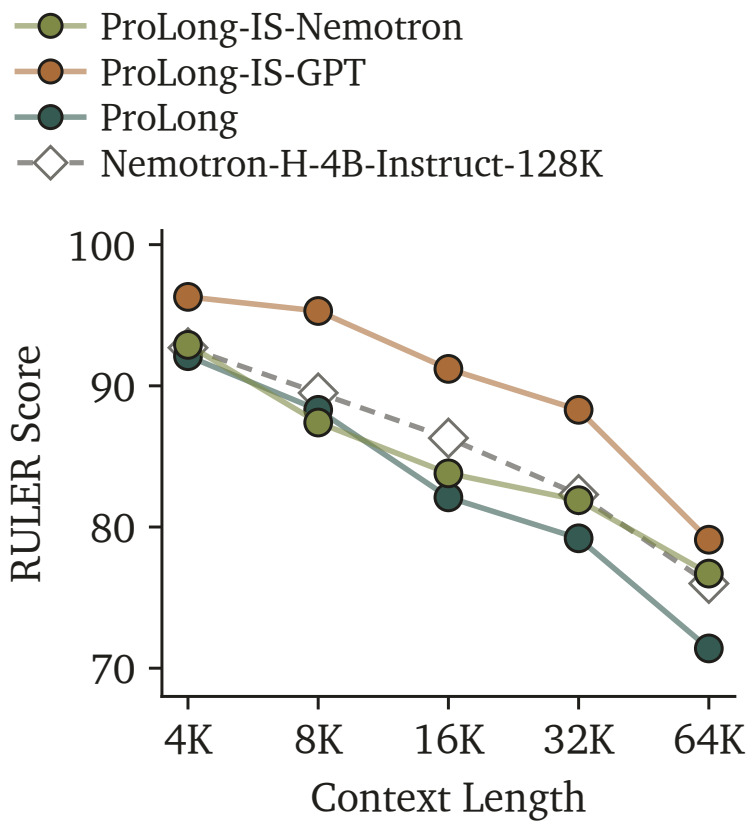

\paragraph{Self-improvement loop.} Beyond the external teachers, we use a Nemotron-H-4B-64K model trained on the original ProLong data to generate LDIS supervision. This setting asks whether LDIS can improve long-context capability by bootstrapping the existing data without an external teacher.

\begin{wraptable}{r}{0.57\textwidth}
\vspace{-1.4em}
\centering
\small
\setlength{\tabcolsep}{2pt}
\renewcommand{\arraystretch}{0.94}
\captionsetup{font=small,skip=6pt}
\caption{RULER scores of Nemotron-H-4B-64K-ProLong/Self.}
\label{tab:nemotron_self_ruler}
\begin{tabularx}{\linewidth}{>{\raggedright\arraybackslash}p{0.44\linewidth}*{5}{>{\raggedleft\arraybackslash}X}}
\toprule[0.6pt]
\textbf{Model} & 4K & 8K & 16K & 32K & 64K \\
\midrule[0.35pt]
\textcolor{black!70}{Nemotron-H-4B-64K-ProLong} & 92.1 & 88.3 & 82.1 & 79.2 & 71.4 \\
\rowcolor{nvgreen!5}\textcolor{nvgreen!65!black}{\textbf{Nemotron-H-4B-64K-Self}} & 92.1 & 88.8 & 83.2 & 81.0 & 75.7 \\
\textcolor{black!60}{\textit{Gain}} & \textcolor{black!60}{+0.0} & \textcolor{black!60}{+0.5} & \textcolor{black!60}{+1.1} & \textcolor{black!60}{+1.8} & \textcolor{black!60}{+4.3} \\
\bottomrule[0.6pt]
\end{tabularx}
\vspace{-0.7em}
\end{wraptable}
We implement this protocol as follows, illustrated in Figure~\ref{fig:self_improvement_loop}.
We first train Nemotron-H-4B-64K on the original ProLong data, denoting the resulting model Nemotron-H-4B-64K-ProLong. We then use this model as the teacher $\pi_t$ and apply LDIS to the original ProLong dataset, producing ProLong-IS-Self. We train a new student from the same 8K base on this augmented data, resulting in Nemotron-H-4B-64K-Self.
Table~\ref{tab:nemotron_self_ruler} compares this model with the ProLong baseline on RULER across five context lengths.
The new student matches its ProLong-trained teacher at 4K and improves at every length from 8K to 64K. The largest gain is at 64K, where the score rises from 71.4 to 75.7.
These results support self-improvement through LDIS-generated supervision without an external teacher.

%% file: figures/self_improvement_loop.tex
\begingroup
\definecolor{loopgreen}{HTML}{345A51}
\definecolor{loopquestion}{HTML}{7E8A45}
\definecolor{loopanswer}{HTML}{AA6D39}
\definecolor{loopink}{HTML}{1F1E1B}
\begin{tikzpicture}[
  font=\sffamily,
  >={Stealth[length=2.8mm]},
  stage/.style={draw=black!45, line width=0.8pt, rounded corners=4pt,
    fill=black!3, minimum width=44mm, minimum height=19mm, inner sep=0pt},
  stagetitle/.style={font=\normalsize\bfseries, text=black!88,
    align=center, text width=39mm},
  stagebody/.style={font=\small, text=black,
    align=center, text width=39mm},
  sub/.style={font=\small, text=black!60, align=center},
  flow/.style={->, loopgreen!80, line width=1.8pt},
  init/.style={->, black!50, line width=0.9pt},
  seg/.style={draw=black!25, line width=0.6pt, rounded corners=1.5pt,
    minimum height=4.3mm, inner sep=1pt, font=\small},
]
\node[stage] (base) at (2.2,0) {};
\node[stage] (baseline) at (8.2,1.70) {};
\node[stage] (teacher) at (14.2,1.70) {};
\node[stage] (selftrain) at (8.2,-1.55) {};
\node[stage] (student) at (14.2,-1.55) {};

\node[stagetitle] at ($(base.north)+(0,-4mm)$) {Shared initialization};
\node[stagebody] at ($(base.center)+(0,-0.5mm)$)
  {Nemotron-H-4B-\\Base-8K};
\node[sub] at ($(base.south)+(0,3mm)$) {same initial weights};

\node[stagetitle] at ($(baseline.north)+(0,-3.5mm)$) {1. Baseline training};
\node[stagebody] at ($(baseline.center)+(0,2mm)$) {ProLong};
\foreach \x in {7.35,8.2,9.05}{
  \node[seg, fill=loopgreen!10, text=loopink, minimum width=7.5mm]
    at (\x,1.48) {doc};
}
\node[sub] at ($(baseline.south)+(0,3mm)$) {CPT + SFT};

\node[stagetitle] at ($(teacher.north)+(0,-4mm)$) {Internal teacher $\pi_t$};
\node[stagebody] at ($(teacher.center)+(0,-0.5mm)$)
  {Nemotron-H-4B-64K-\\ProLong};
\node[sub] at ($(teacher.south)+(0,3mm)$) {no external teacher};

\node[stagetitle] at ($(selftrain.north)+(0,-3.5mm)$) {3. LDIS training};
\node[stagebody] at ($(selftrain.center)+(0,2mm)$) {ProLong-IS-Self};
\node[seg, fill=loopgreen!10, text=loopink, minimum width=7.5mm]
  at (7.35,-1.77) {doc};
\node[seg, fill=loopquestion!14, text=loopquestion, minimum width=7.5mm]
  at (8.2,-1.77) {Q};
\node[seg, fill=loopanswer!16, text=loopanswer, minimum width=7.5mm]
  at (9.05,-1.77) {A};
\node[sub] at ($(selftrain.south)+(0,3mm)$) {CPT + SFT};

\node[stagetitle] at ($(student.north)+(0,-4mm)$) {Self-trained model};
\node[stagebody] at ($(student.center)+(0,-0.5mm)$)
  {Nemotron-H-4B-64K-\\Self};
\node[sub] at ($(student.south)+(0,3mm)$) {64K context};

\draw[black!50, line width=0.9pt] (base.east) -- (5.2,0);
\draw[init, rounded corners=4pt] (5.2,0) |- (baseline.west);
\draw[init, rounded corners=4pt] (5.2,0) |- (selftrain.west);
\draw[flow] (baseline.east) -- (teacher.west);
\draw[flow] (selftrain.east) -- (student.west);

\draw[flow, rounded corners=4pt]
  (teacher.south) -- (14.2,0) -- (8.2,0) -- (selftrain.north);
\node[stagetitle, text width=57mm, anchor=south] at (11.2,0.02)
  {2. LDIS on original ProLong};
\node[sub, anchor=north] at (11.2,-0.12)
  {Generate, filter, and insert QA};
\end{tikzpicture}
\endgroup

%% file: sections/ablation.tex
\section{Ablation Studies}\label{sec:ablation}

\paragraph{Ablation study 1: QA insertion position.}
A natural alternative to interleaving is to place all teacher-generated QA pairs together at the end of the training row. Both arrangements can require distant evidence, but they expose the student to different distributions of prefixes at answer positions.
We compare ProLong-IS-Qwen with ProLong-IS-Qwen-End under the same training recipe. The End variant reorders each interleaved row.

\Needspace{10\baselineskip}
\begin{wraptable}{r}{0.5\textwidth}
\vspace{-1.4em}
\centering
\small
\setlength{\tabcolsep}{2pt}
\renewcommand{\arraystretch}{0.94}
\captionsetup{font=small,skip=6pt}
\caption{QA insertion position ablation on Qwen3.5-4B-SWA-2FA after the 64K adaptation stage.}
\label{tab:ablation_1}
\begin{tabularx}{\linewidth}{>{\raggedright\arraybackslash}p{0.42\linewidth}*{4}{>{\raggedleft\arraybackslash}X}}
\toprule[0.6pt]
\textbf{Model} & 4K & 8K & 16K & 32K \\
\midrule[0.35pt]
\textcolor{black!70}{ProLong} & 99.3 & 96.7 & 88.7 & 75.8 \\
\textcolor{black!70}{ProLong-IS-Qwen-End} & 97.8 & 94.2 & 89.5 & 78.8 \\
\rowcolor{nvgreen!5}\textcolor{nvgreen!65!black}{\textbf{ProLong-IS-Qwen}} & 97.7 & 96.3 & 92.4 & 89.1 \\
\textcolor{black!60}{\textit{Gain} (v.s. End)} & \textcolor{black!60}{-0.1} & \textcolor{black!60}{+2.1} & \textcolor{black!60}{+2.9} & \textcolor{black!60}{+10.3}  \\
\bottomrule[0.6pt]
\end{tabularx}
\vspace{-0.7em}
\end{wraptable}

Table~\ref{tab:ablation_1} shows that the benefit of interleaving QA pairs rather than placing them all at the end grows with evaluation length.
These two variants perform similarly at 4K (97.7 vs.\ 97.8), but interleaving improves over the end-only placement by 2.1, 2.9, and 10.3 points at 8K, 16K, and 32K, respectively.
These results support distributing supervision across the document rather than concentrating it at its end.

\paragraph{Ablation study 2: Answer-loss normalization.}
We compare separate answer normalization with a global average over document and answer tokens.
Specifically, the global token averaging uses a single next-token-prediction objective over both original-document and inserted answer tokens, masking only question tokens from the loss.
For unaugmented documents, we take $\widetilde{x}^{(n)}_t=x^{(n)}_t$ and $\mathbf{1}^{(n)}_{t,\mathrm{ans}}=0$.
The complete training loss is
\begin{align}\label{eq: global aug loss}
\mathcal{L}_{\mathrm{aug}}^{\mathrm{global}}(\pi_s;\widetilde{\mathcal{D}}) := -\frac{\sum_{n=1}^{N}\sum_{t=1}^{L}\bigl(\mathbf{1}^{(n)}_{t,\mathrm{orig}}+\mathbf{1}^{(n)}_{t,\mathrm{ans}}\bigr)\log\pi_s\bigl(\widetilde{x}^{(n)}_t\mid\widetilde{x}^{(n)}_{<t}\bigr)}{\sum_{n=1}^{N}\sum_{t=1}^{L}\bigl(\mathbf{1}^{(n)}_{t,\mathrm{orig}}+\mathbf{1}^{(n)}_{t,\mathrm{ans}}\bigr)}.
\end{align}
The denominator counts all supervised tokens, so original-document and answer tokens receive equal per-token weight, without a separate $\mathcal{L}_{\mathrm{QA}}$ loss term or a weighting coefficient $\lambda$.
The question tokens remain visible in the causal input but receive no direct supervision.

\Needspace{11\baselineskip}
\begin{wraptable}{r}{0.55\textwidth}
\vspace{-1.4em}
\centering
\small
\setlength{\tabcolsep}{2pt}
\renewcommand{\arraystretch}{0.94}
\captionsetup{font=small,skip=6pt}
\caption{Answer-loss normalization ablation on Qwen3.5-4B-SWA-2FA after the 64K adaptation stage.}
\label{tab:ablation_2_1}
\begin{tabularx}{\linewidth}{>{\raggedright\arraybackslash}p{0.48\linewidth}*{4}{>{\raggedleft\arraybackslash}X}}
\toprule[0.6pt]
\textbf{Model} & 4K & 8K & 16K & 32K \\
\midrule[0.35pt]
\textcolor{black!70}{ProLong} & 99.3 & 96.7 & 88.7 & 75.8 \\
\textcolor{black!70}{ProLong-IS-Qwen (global avg.)} & 97.8 & 95.0 & 89.1 & 79.9 \\
\rowcolor{nvgreen!5}\textcolor{nvgreen!65!black}{\textbf{ProLong-IS-Qwen} (QA avg.)} & 97.7 & 96.3 & 92.4 & 89.1 \\
\textcolor{black!60}{\textit{Gain} (v.s. global avg.)} & \textcolor{black!60}{-0.1} & \textcolor{black!60}{+1.3} & \textcolor{black!60}{+3.3} & \textcolor{black!60}{+9.2}  \\
\bottomrule[0.6pt]
\end{tabularx}
\vspace{-0.7em}
\end{wraptable}

Table~\ref{tab:ablation_2_1} separates the contributions of data augmentation and answer weighting. Adding interleaved QA with global averaging alone improves over ProLong by 0.4 and 4.1 points at 16K and 32K, respectively. Separately normalizing the answer loss can yield further gains of 3.3 and 9.2 points at these lengths. These results support both adding prefix-grounded answer targets and giving them sufficient weight.

\paragraph{Ablation study 3: Long-range versus local QAs.}
We estimate the dependency distance of $3{,}165$ inserted QAs by measuring how much of the teacher's answer likelihood is recovered from a truncated prefix (Appendix~\ref{app:qa-distance}). At the $50\%$ recovery threshold, $63.9\%$ need evidence beyond the 4K attention window, with a median dependency distance of 8K tokens. Only $2.5\%$ are answerable without context. Earlier inserted QAs shorten the estimated dependency for only $11\%$ of QAs.

\Needspace{10\baselineskip}
\begin{wraptable}{r}{0.5\textwidth}
\vspace{-1.4em}
\centering
\small
\setlength{\tabcolsep}{1.5pt}
\renewcommand{\arraystretch}{0.94}
\captionsetup{font=small,skip=6pt}
\caption{RULER scores after 64K adaptation with distant-only or local-only QA supervision.}
\label{tab:distant_local_main}
\begin{tabularx}{\linewidth}{l*{5}{>{\raggedleft\arraybackslash}X}}
\toprule[0.6pt]
\textbf{Model} & 4K & 8K & 16K & 32K & 64K \\
\midrule[0.35pt]
ProLong & 99.3 & 96.7 & 88.7 & 75.8 & 60.7 \\
\rowcolor{nvgreen!5}\textcolor{nvgreen!65!black}{\textbf{ProLong-IS-Qwen}} & 97.7 & 96.3 & 92.4 & 89.1 & 74.8 \\
\midrule[0.35pt]
Local-only QAs & 96.7 & 91.5 & 79.9 & 68.8 & 55.4 \\
Distant-only QAs & 97.4 & 95.4 & 88.4 & 81.7 & 64.6 \\
\textit{Gain} (v.s. local) & +0.7 & +3.9 & +8.5 & +12.9 & +9.3 \\
\bottomrule[0.6pt]
\end{tabularx}
\vspace{-0.7em}
\end{wraptable}

We train on distant-grounded and locally answerable QAs separately, matching the QA count, the number of answer tokens, and the distribution of insertion positions. The distant-only and local-only runs score $37.9$ and $31.1$ on the five-benchmark average, respectively (Table~\ref{tab:distant_local}). Table~\ref{tab:distant_local_main} shows that the RULER gap grows from $0.7$ points at 4K to $12.9$ at 32K. The local-only run falls below ProLong at every evaluation length. With $7\%$ of the full recipe's QA volume, the distant subset recovers about half of its average-score gain over ProLong ($34.9$).

\par\WFclear
\paragraph{Ablation study 4: Other synthetic long-context data.}
\begin{wraptable}{r}{0.56\textwidth}
\vspace{-0.15em}
\centering
\footnotesize
\setlength{\tabcolsep}{1.5pt}
\renewcommand{\arraystretch}{0.9}
\captionsetup{font=small,skip=6pt}
\caption{64K evaluation with and without LDIS. ProLong + LDIS is ProLong-IS-Qwen (Table~\ref{tab:qwen_swa_64k_results}). The five-benchmark average excludes RULER@32K.}
\label{tab:synthetic_main}
\begin{tabular*}{\linewidth}{@{\extracolsep{\fill}}l*{7}{r}@{}}
\toprule[0.6pt]
\textbf{Training data} & \makecell{RULER\\@32K} & \makecell{RULER\\@64K} & \makecell{HELMET\\@64K} & \makecell{MRCR-2\\@64K} & \makecell{LB-V2-S\\(64K)} & AA-LCR & Avg. \\
\midrule[0.35pt]
ProLong & 75.8 & 60.7 & 26.8 & 32.8 & 33.6 & 20.5 & 34.9 \\
\rowcolor{nvgreen!5}\hspace*{0.8em}+ LDIS & 89.1 & 74.8 & 34.5 & 34.3 & 40.0 & 24.0 & 41.5 \\
\midrule[0.35pt]
Untie the Knots & 76.4 & 61.0 & 27.8 & 31.0 & 31.7 & 19.8 & 34.2 \\
\rowcolor{nvgreen!5}\hspace*{0.8em}+ LDIS & 86.3 & 78.3 & 33.4 & 35.8 & 41.5 & 21.8 & 42.2 \\
NExtLong & 74.6 & 58.9 & 24.9 & 28.4 & 34.3 & 16.3 & 32.6 \\
\rowcolor{nvgreen!5}\hspace*{0.8em}+ LDIS & 84.9 & 71.0 & 33.1 & 36.0 & 43.8 & 22.5 & 41.3 \\
\midrule[0.35pt]
Longmino & 77.5 & 61.4 & 27.7 & 27.3 & 33.5 & 16.3 & 33.2 \\
\rowcolor{nvgreen!5}\hspace*{0.8em}+ LDIS & 83.1 & 67.3 & 30.2 & 35.0 & 37.9 & 20.0 & 38.1 \\
\bottomrule[0.6pt]
\end{tabular*}
\vspace{-0.7em}
\end{wraptable}
Table~\ref{tab:synthetic_main} compares two methods that restructure ProLong documents without adding QA targets about their content. Untie the Knots \citep{tian2025untie} and NExtLong \citep{gao2025nextlong} average $34.2$ and $32.6$, respectively, compared with $34.9$ for ProLong. LDIS improves every benchmark for both methods, raising their averages by $8.0$ and $8.7$ points to $42.2$ and $41.3$. Both combinations reach the level of ProLong-IS-Qwen ($41.5$), suggesting that QA supervision complements document restructuring.

On the Dolma~3 Longmino corpus \citep{olmo3_2025}, LDIS raises the average by $4.9$ points, from $33.2$ to $38.1$. The smaller gain is consistent with fewer rows carrying QAs ($20\%$ for Longmino versus $63\%$ for ProLong). Longmino augmentation is restricted to rows built around a document of at least 32K tokens that carries none of the corpus's existing synthetic tasks. Appendix~\ref{app:baseline-details} describes the baseline implementations.
\par\WFclear

\Needspace{0.32\textheight}
\paragraph{Ablation study 5: Hyperparameter sensitivity.}
\begin{wrapfigure}{r}{0.32\textwidth}
\vspace{-1.4em}
\centering
\captionsetup{skip=4pt}
\caption{Qwen LR sweep by averaging RULER@\{4,8,16,32\}K.}
\label{fig:learning_rate_ablation}
\includegraphics[width=\linewidth]{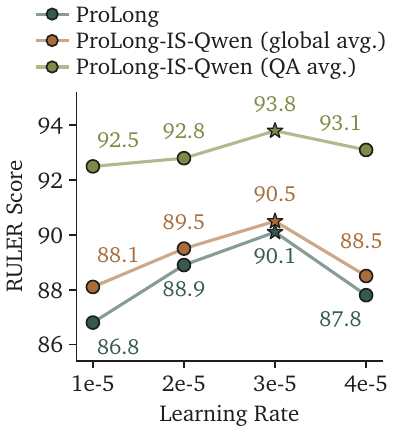}
\vspace{-2em}
\end{wrapfigure}
We sweep the learning rate $\eta$ for the Qwen adaptation experiments under three training recipes: ProLong, ProLong-IS-Qwen (global avg.), and ProLong-IS-Qwen (QA avg.).
For each recipe, we compare $\eta\in\{1,2,3,4\}\times10^{-5}$.
Figure~\ref{fig:learning_rate_ablation} reports the mean RULER accuracy over 4K, 8K, 16K, and 32K contexts.
All three recipes attain their best score in this sweep at $\eta=3\times10^{-5}$, where QA averaging reaches 93.8, compared with 90.5 for global averaging and 90.1 for ProLong.
The ranking remains unchanged across all four learning rates: global averaging improves over ProLong by 0.4--1.3 points, while QA averaging yields gains of 3.7--5.7 points.
Even the lowest score with QA averaging (92.5) exceeds the best score of either alternative.
These results suggest that the benefit of QA-specific loss normalization persists across the tested learning rates, rather than depending on a single favorable setting.
We additionally ablate the QA-loss weight $\lambda\in\{0.25,0.5,0.75\}$.
At the experimented scale considered here, the three settings yield comparable scores, suggesting limited sensitivity to the loss weight within this range.
\par\WFclear

%% file: sections/conclusion.tex
\section{Conclusion}\label{sec:conclusion}

In this work we propose LDIS, a data augmentation and training pipeline that strengthens supervision for long-range dependencies by interleaving prefix-grounded QA pairs with natural text and normalizing document and answer losses separately.
Under matched training token budgets, LDIS improves the average score across five long-context benchmarks for both Qwen adaptation and Nemotron context extension while largely preserving general capabilities.
We also demonstrated a self-improvement loop without an external teacher by using a model trained on unaugmented text to supervise a new student initialized from the same base checkpoint.

%% file: sections/appendix/prolong.tex
\section{The ProLong Dataset}
\label{sec:appendix-prolong}

\paragraph{Release and original training recipe.}
The ProLong data release accompanies the long-context continued-pretraining study of \citet{gao2025train} and provides separately packed 64K and 512K corpora.\footnote{\href{https://huggingface.co/datasets/princeton-nlp/prolong-data-64K}{\texttt{princeton-nlp/prolong-data-64K}} and \href{https://huggingface.co/datasets/princeton-nlp/prolong-data-512K}{\texttt{princeton-nlp/prolong-data-512K}}.}
The records are tokenized with the Llama-3 tokenizer and packed to 65,536 or 524,288 tokens; document-boundary indices permit cross-document attention masking.
In the original recipe, Llama-3-8B-Instruct is continually trained for 20B tokens at 64K and then for another 20B tokens at 512K before supervised fine-tuning on UltraChat \citep{gao2025train}.
We use the released corpora, rather than the ProLong model weights, as the common data source for our ProLong and ProLong-IS recipes.

\paragraph{Domain mixture and length curriculum.}
ProLong combines native long-context sources with a curated short-context mixture.
Its data ablations identify books and repository-level code as complementary long-document sources and show that retaining high-quality short-context data is important for both long- and short-context downstream performance \citep{gao2025train}.
The two training stages use the same global domain mixture: 30\% code repositories, 30\% books, 3\% textbooks, and 37\% ShortMix.
Only the sequence-length composition within each domain changes between stages, as summarized in Table~\ref{tab:prolong-data-mixture}.
Within ShortMix, FineWeb-Edu and FineWeb each account for 27\%, Wikipedia and StackExchange each account for 11\%, and Tulu-v2, OpenWebMath, and ArXiv each account for 8\% \citep{gao2025train}.

\begin{table}[H]
\centering
\small
\setlength{\tabcolsep}{5pt}
\renewcommand{\arraystretch}{1.12}
\caption{The final ProLong mixture and length curriculum \citep{gao2025train}. Global shares apply to both stages; Stage~2 percentages are conditional within each domain.}
\label{tab:prolong-data-mixture}
\begin{tabularx}{\textwidth}{@{}p{0.20\textwidth}p{0.15\textwidth}X X@{}}
\toprule
\textbf{Component} & \textbf{Global share} & \textbf{Stage 1: 64K} & \textbf{Stage 2: up to 512K} \\
\midrule
Code repositories & 30\% & Native 64K rows & 50\% at 64K; 50\% at 512K \\
Books & 30\% & Native 64K rows & 83\% at 64K; 17\% at 512K \\
Textbooks & 3\% & Packed at 64K & Packed at 512K \\
ShortMix & 37\% & Short documents packed to 64K & Short documents packed to 512K \\
\bottomrule
\end{tabularx}
\end{table}

\paragraph{Use in this work.}
We retokenize ProLong for each student while retaining the global shares in Table~\ref{tab:prolong-data-mixture}.
The three LDIS-augmented domains in Table~\ref{tab:prolong-use-in-work} are \textcolor{nvgreen}{\texttt{book}}, \textcolor{nvgreen}{\texttt{textbooks}}, and \textcolor{nvgreen}{\texttt{thestackv1\_concat\_by\_repo}}.

\begin{table}[H]
\centering
\small
\setlength{\tabcolsep}{3pt}
\renewcommand{\arraystretch}{1.04}
\caption{ProLong usage in our experiments. Token budgets are measured after augmentation and matched between ProLong and ProLong-IS; unlisted rows remain unchanged. The two Qwen3.5-4B-SWA stages use 14B tokens in total.}
\label{tab:prolong-use-in-work}
\begin{tabularx}{\textwidth}{@{}p{0.30\textwidth}ccp{0.19\textwidth}X@{}}
\toprule
\textbf{Experiment} & \textbf{Ctx.} & \textbf{Tokens} & \textbf{Source} & \textbf{LDIS scope} \\
\midrule
Qwen3.5-SWA (0.8B / 2B) & 64K & 1.5B / 4B & 64K split & All three single-doc domains \\
Qwen3.5-4B-SWA, Stage~1 & 64K & 7B & 64K split & All three single-doc domains \\
Qwen3.5-4B-SWA, Stage~2 & 256K & 7B & 512K split $\rightarrow$ 256K & Native 512K row from single-doc domains \\
Nemotron-H & 64K & 7B & 64K split & All three single-doc domains \\
\bottomrule
\end{tabularx}
\end{table}

%% file: sections/appendix/seed_prompts.tex
\newpage
\section{Full Seed-Prompt Pool}
\label{sec:appendix-seed-prompts}

Our seed-prompt pool contains 29 prompts organized into ten categories that target retrieval, integration, tracking, aggregation, and synthesis over long contexts.
For each insertion point, we sample one prompt uniformly at random and append it to the accumulated causal prefix. The same output-rule tail is attached to every prompt. Figure~\ref{fig:seed_prompt_examples} visualizes three representative prompts; the complete pool is reproduced below.

\definecolor{appendixruleC}{HTML}{2F7F83}
\newlength{\appendixseedboxwidth}
\setlength{\appendixseedboxwidth}{\dimexpr\linewidth-12pt\relax}
\tikzset{
  appendix seed prompt/.style={draw=black!45, line width=0.7pt, rounded corners=4pt,
                               fill=black!3, align=left, text width=\appendixseedboxwidth,
                               inner sep=5pt, font=\scriptsize},
  appendix seed rules/.style={draw=appendixruleC!65, line width=0.7pt, rounded corners=4pt,
                              fill=appendixruleC!8, align=left, text width=\appendixseedboxwidth,
                              inner sep=5pt, font=\scriptsize},
}
\newcommand{\appendixseedrule}[1]{\\[-1pt]\hspace*{0.8em}{\color{black!55}--}~#1}
\newcommand{\appendixseedprompt}[2]{
  \par\noindent
  \begin{tikzpicture}[font=\sffamily,every node/.style={transform shape}]
    \node[appendix seed prompt] {
      {\scriptsize\bfseries\color{nvgreen}#1}\\[-1pt]
      \textbf{Seed prompt.} #2\\[2pt]
      \textbf{IMPORTANT output rules:} shared across the pool.
    };
  \end{tikzpicture}\par\vspace{2.2mm}
}

\paragraph{Prompt-level safeguards.} The following output-rule tail is appended to every sampled seed prompt.
\par\vspace{1.2mm}
\noindent
\begin{tikzpicture}[font=\sffamily,every node/.style={transform shape}]
  \node[appendix seed rules] {
    {\scriptsize\bfseries\color{appendixruleC}IMPORTANT output rules:}
    \appendixseedrule{The question must be a standalone natural-language question that stands alone OUTSIDE the document.}
    \appendixseedrule{The question must NOT mention or reference ``chunk,'' ``section number,'' ``passage,'' ``the document,'' ``the text above,'' ``recently read,'' ``earlier in the text,'' ``later in the text,'' or any similar meta-phrase about the surrounding text or about how it was presented.}
    \appendixseedrule{You MAY connect facts that are far apart, but always identify each fact by the NAMES of the people, places, terms, equations, code symbols, or events involved---never by where it sits in the text.}
    \appendixseedrule{If you mention any chapter / section / part / figure / table label (e.g. ``Chapter 5,'' ``Section 3.2,'' ``Part II,'' ``Figure 4''), that EXACT label MUST already appear verbatim in the text above. Otherwise refer to the content by NAMES of characters, places, terms, equations, or events.}
    \appendixseedrule{Refer to people, places, terms, and concepts by their NAMES from the text, not by their position in the text.}
    \appendixseedrule{Output the question only---no preamble (no ``Based on the text...,'' no ``**Item:**,'' no ``Question:''), no quotation, no labels.}
  };
\end{tikzpicture}

\paragraph{Seed prompts.}
Each box below gives one complete seed prompt.

\appendixseedprompt{A1\hspace{0.6em}LONG-DISTANCE SINGLE-FACT RECALL}{Scan the WHOLE text above, from its very beginning to its end, and pick ONE specific factual detail (a name, date, number, identifier, equation, code symbol, place, or technical term) that was introduced EARLY ON and is easy to overlook. Write a single question whose answer is that detail. Prefer a fact stated long before the end of the text rather than something near the end.}

\appendixseedprompt{A2\hspace{0.6em}LONG-DISTANCE SINGLE-FACT RECALL}{Choose a concrete value that appears exactly once anywhere in the text above---an exact figure, a coined term, a proper name, an account/ID number, a function name, or a constant. Write a single retrieval question that asks the reader to recover that precise value. The value may have been introduced anywhere in the text, near the start or the middle; favour ones that are far from where the reading currently ends.}

\appendixseedprompt{A3\hspace{0.6em}LONG-DISTANCE SINGLE-FACT RECALL}{Identify a specific attribute attached to a named entity somewhere in the text above (e.g. a character's title, a city's population, a variable's assigned value, a parameter's default, a date associated with an event). Write one question asking for that attribute, naming the entity explicitly. The entity may have been introduced at any point in the text.}

\appendixseedprompt{B1\hspace{0.6em}MULTI-HOP ACROSS DISTANT PARTS}{Find TWO related facts that appear in DIFFERENT, well-separated parts of the text above (ideally one early and one later). Write a single question that can only be answered by combining both facts---a two-hop question. Name the entities involved so the question stands on its own. Example shape: ``Who \textless{}relation-from-fact-1\textgreater{} the \textless{}thing\textgreater{} that \textless{}property-from-fact-2\textgreater{}?''}

\appendixseedprompt{B2\hspace{0.6em}MULTI-HOP ACROSS DISTANT PARTS}{Locate a chain of references in the text above where one named entity is described in one place and connected to another named entity elsewhere. Write a single multi-hop question that forces the reader to follow that connection from one named entity to the other to reach the answer.}

\appendixseedprompt{B3\hspace{0.6em}MULTI-HOP ACROSS DISTANT PARTS}{Write ONE bridging question whose answer depends on linking an early statement to a later one---for instance, a cause introduced earlier with an effect mentioned later, or a definition given once and then used again under a different name. Identify both endpoints by name, not by position.}

\appendixseedprompt{C1\hspace{0.6em}VARIABLE / STATE TRACKING}{Find a quantity, status, score, balance, position, or assignment in the text above that CHANGES or is UPDATED more than once as the text progresses. Write a single question asking for its FINAL or current value (or who/what holds it now), such that answering correctly requires following the updates across the whole text. Name the entity being tracked.}

\appendixseedprompt{C2\hspace{0.6em}VARIABLE / STATE TRACKING}{Identify a named variable, character, object, or account whose state is established early and then modified later in the text above. Write one question that can only be answered correctly by tracking that entity through its changes from where it was introduced to the latest mention.}

\appendixseedprompt{C3\hspace{0.6em}VARIABLE / STATE TRACKING}{Pick a value that is defined once and then re-bound or reassigned through one or more intermediate references in the text above (e.g. A is set, B is set from A, the answer depends on resolving B back to its root). Write a single question that requires resolving that chain of bindings. Refer to each link by its name.}

\appendixseedprompt{D1\hspace{0.6em}AGGREGATION / COUNTING / LISTING}{Identify a category of items that recurs throughout the text above (e.g. all the cities visited, all the function names defined, all the people who spoke, all the dates mentioned, all the error codes). Write a single question asking the reader to LIST every member of that category that appears anywhere in the text, naming the category precisely.}

\appendixseedprompt{D2\hspace{0.6em}AGGREGATION / COUNTING / LISTING}{Find something that occurs MULTIPLE times across the text above. Write a single counting question---``How many times does \textless{}named thing\textgreater{} happen?'' or ``How many distinct \textless{}named category\textgreater{} are mentioned?''---whose answer requires scanning the whole text, not just the latest part.}

\appendixseedprompt{D3\hspace{0.6em}AGGREGATION / COUNTING / LISTING}{Pick a named entity (a person, place, term, or symbol) that appears in several different parts of the text above. Write a single question that asks the reader to gather and report ALL the distinct values, roles, or facts associated with that entity across the entire text (multi-value retrieval). Name the entity.}

\appendixseedprompt{D4\hspace{0.6em}AGGREGATION / COUNTING / LISTING}{Determine which named item is the most frequent / most prominent / most repeated of its kind across the whole text above (e.g. the most mentioned character, the most-called function, the most-cited source). Write a single question asking for that superlative, phrased so the reader must aggregate over the entire text.}

\appendixseedprompt{E1\hspace{0.6em}COMPARISON / CONTRAST}{Find two named things in the text above that can be meaningfully compared and that are introduced FAR APART (one earlier, one later)---two characters, two methods, two figures, two configurations, two events. Write a single comparison question (which is larger / earlier / faster / different how?) that names both and requires recalling both.}

\appendixseedprompt{E2\hspace{0.6em}COMPARISON / CONTRAST}{Identify a property of a named entity stated early in the text above and a corresponding property of a related entity stated later. Write one question asking how the two differ or which one satisfies some condition, naming both entities.}

\appendixseedprompt{E3\hspace{0.6em}COMPARISON / CONTRAST}{Write a single question that asks whether a claim, value, or description given early in the text above is consistent with---or contradicted by---something said later. Identify both statements by the names of the entities they concern.}

\appendixseedprompt{F1\hspace{0.6em}ORDERING / TEMPORAL RELATIONS}{Pick a clearly identifiable event, step, or state in the text above. Write a single question asking what happened (or what was true) IMMEDIATELY BEFORE it, or what led to it---anchoring the named event but requiring the reader to recall earlier material to answer.}

\appendixseedprompt{F2\hspace{0.6em}ORDERING / TEMPORAL RELATIONS}{Find a sequence of events, steps, or stages described across the text above. Write a single ordering question---``Which happened first, X or Y?'' or ``What came after X?''---naming the events involved, where X and Y are separated by a long span of text.}

\appendixseedprompt{F3\hspace{0.6em}ORDERING / TEMPORAL RELATIONS}{Identify the FIRST occurrence or the ORIGIN of some named thing in the text above (the first time a character appears, where a term is first defined, the initial value before any changes). Write a single question asking for that earliest state, naming the thing.}

\appendixseedprompt{G1\hspace{0.6em}WHOLE-PREFIX SUMMARIZATION}{Write a single instruction asking the reader to summarise the MAIN developments, arguments, or plot across EVERYTHING in the text above, from beginning to end, in a few sentences. Anchor it on the central named subject so the instruction stands alone.}

\appendixseedprompt{G2\hspace{0.6em}WHOLE-PREFIX SUMMARIZATION}{Write a single instruction asking the reader to give the overall outcome, conclusion, or current situation that the WHOLE text above has built up to---requiring synthesis of early and late material. Name the central subject.}

\appendixseedprompt{G3\hspace{0.6em}WHOLE-PREFIX SUMMARIZATION}{Write a single instruction asking the reader to trace how a named entity, theme, or quantity EVOLVES over the full span of the text above---what it was at the start versus what it is by the end.}

\appendixseedprompt{H1\hspace{0.6em}ENTITY / COREFERENCE RESOLUTION}{Find a named entity in the text above that is later referred to by a different name, alias, title, role, or pronoun-heavy description far from where it was introduced. Write a single question that uses one of those references and asks the reader to identify WHO or WHAT it is, resolvable only by recalling the original introduction.}

\appendixseedprompt{H2\hspace{0.6em}ENTITY / COREFERENCE RESOLUTION}{Identify a role, position, or description in the text above (e.g. ``the person who founded the company,'' ``the function that validates input,'' ``the city where the treaty was signed'') whose referent is established early. Write a single question asking the reader to name that referent.}

\appendixseedprompt{H3\hspace{0.6em}ENTITY / COREFERENCE RESOLUTION}{Pick an entity introduced early in the text above and described again much later under additional detail. Write one question that requires matching the two mentions to answer---confirming they are the same entity and reporting a fact that needs both mentions.}

\appendixseedprompt{I1\hspace{0.6em}MULTI-PASSAGE SYNTHESIS}{Write a single, natural open-domain-style question whose answer is stated somewhere in the text above but NOT near its end---the kind of factual question a reader might ask, answerable from one specific spot in the earlier or middle portion of the text. Anchor it on named content so it stands alone.}

\appendixseedprompt{I2\hspace{0.6em}MULTI-PASSAGE SYNTHESIS}{Pose a single question that a reader could only answer by locating the one relevant fact among everything in the text above and ignoring unrelated material. Anchor it on a specific named subject, and prefer evidence that is not in the most recent part.}

\appendixseedprompt{J1\hspace{0.6em}CHUNK-LOCAL RECALL}{Generate ONE question that tests knowledge of a specific factual detail introduced in the MOST RECENTLY ADDED portion of the text above (the latest part the reader has just finished). Anchor the question on a concrete surface element (name, date, number, identifier, equation, code symbol, place, or technical term) from that latest portion. The reader may consult any part of the document to answer.}

\appendixseedprompt{J2\hspace{0.6em}CHUNK-LOCAL RECALL}{Find a term, concept, function, character, variable, or entity that is NEWLY introduced in the MOST RECENTLY ADDED part of the text above and not mentioned earlier. Write a single question asking the reader to define or describe this newly introduced item, referring to it by its EXACT name from the text.}

%% file: sections/appendix/qa_and_synthetic_data.tex
\newpage
\section{Additional Analyses of QA Dependency and Synthetic-Data Baselines}\label{app:new-experiments}

This appendix analyzes the source of the gains from LDIS and compares it with other synthetic long-context data.
The QA-subset and synthetic-data comparisons use Qwen3.5-4B-SWA-2FA, the 64K stage of the recipe in Table~\ref{tab:qwen_swa_stage_recipe} (7B training tokens, identical hyperparameters and seed), and the same five long-context benchmarks.
These runs differ only in their training data. For the LDIS variants, Qwen3.5-4B generates the QAs and the student uses the ProLong-IS-Qwen loss.

\subsection{Dependency Distance of the Generated QAs}\label{app:qa-distance}

We first measure how far back the evidence for an inserted QA lies.
For a sample of 3{,}165 QAs from the ProLong-IS-Qwen data, we measure how much of the teacher's answer likelihood is recovered when only the last $W$ tokens before the question are visible, relative to the full prefix.
Earlier inserted QAs inside that window are included, so the measurement reflects what the student actually sees.
Writing $\mathrm{NLL}_W$ for the answer negative log-likelihood under a window of $W$ tokens, we score each QA by
$g(W) = (\mathrm{NLL}_0 - \mathrm{NLL}_W)/(\mathrm{NLL}_0 - \mathrm{NLL}_{\mathrm{full}})$
and report the smallest window at which $g(W)$ exceeds a threshold.

\begin{table}[H]
\centering
\small
\caption{Share of QAs (\%) whose answer gain is recovered from the last $W$ tokens, by threshold. Each percentage is a share of the full sample. The window columns count QAs that reach the threshold within the stated window and exclude closed-book QAs.}
\label{tab:qa_distance}
\begin{tabularx}{\linewidth}{@{}lc*{6}{>{\centering\arraybackslash}X}c@{}}
\toprule
\textbf{Threshold} & Closed-book & $\leq$1K & $\leq$2K & $\leq$4K & $\leq$8K & $\leq$16K & $\leq$32K & Median $W$ \\
\midrule
$0.5$ & 2.5 & 17.6 & 25.6 & 33.6 & 53.4 & 71.2 & 83.0 & 8K \\
$0.9$ & 2.5 & 5.5 & 8.7 & 11.3 & 25.7 & 42.7 & 57.9 & 32K \\
\bottomrule
\end{tabularx}
\end{table}

Table~\ref{tab:qa_distance} gives the distribution. With a threshold of $0.5$, $63.9\%$ of the QAs need more than the 4K attention window, and the median dependency distance is 8K tokens.
With a threshold of $0.9$, $86.2\%$ need more than 4K and the median distance is 32K.
Only $2.5\%$ can be answered with no document context at all, which indicates that the questions are rarely answerable from general knowledge.

\subsection{Distant-Only versus Local-Only QA Supervision}\label{app:distant-local}

We next test whether the gains are attributable to the distant QAs.
Using the same measurement across the ProLong-IS-Qwen training set, we identify \emph{distant} QAs (not answerable from the last 4K tokens and not answerable without context) and \emph{local} QAs (answerable from the last 4K tokens). These subsets account for $63\%$ and $7\%$ of the QAs, respectively.
The local training set keeps all local QAs ($50{,}994$ QAs, $5.12$M answer tokens). The distant set is a subset of the distant QAs selected to match it in the number of QAs, the number of answer tokens and the distribution over insertion positions.
Dropped QAs are not replaced, so both runs carry an equal QA dose, much smaller than that of ProLong-IS-Qwen.

\begin{table}[H]
\centering
\small
\setlength{\tabcolsep}{3pt}
\caption{Long-context evaluation (64K) of distant-only and local-only QA supervision, against the ProLong baseline and full ProLong-IS-Qwen. All rows use Qwen3.5-4B-SWA-2FA and the 64K stage.}
\label{tab:distant_local}
\begin{tabularx}{\linewidth}{@{}>{\raggedright\arraybackslash}p{0.30\linewidth}*{6}{>{\centering\arraybackslash}X}>{\centering\arraybackslash}p{0.06\linewidth}@{}}
\toprule
\textbf{Training data} & \makecell{RULER\\@32K} & \makecell{RULER\\@64K} & \makecell{HELMET\\@64K} & \makecell{MRCR-2\\@64K} & \makecell{LB-V2-S\\(64K)} & AA-LCR & Avg. \\
\midrule
ProLong & 75.8 & 60.7 & 26.8 & 32.8 & 33.6 & 20.5 & 34.9 \\
\rowcolor{nvgreen!5}\textcolor{nvgreen!65!black}{\textbf{ProLong-IS-Qwen} (all QAs)} & \textbf{89.1} & \textbf{74.8} & \textbf{34.5} & \textbf{34.3} & \textbf{40.0} & \textbf{24.0} & \textbf{41.5} \\
Distant-only QAs & 81.7 & 64.6 & 31.0 & 32.8 & 37.9 & 23.0 & 37.9 \\
Local-only QAs & 68.8 & 55.4 & 22.1 & 28.7 & 30.7 & 18.8 & 31.1 \\
\bottomrule
\end{tabularx}
\end{table}

Table~\ref{tab:distant_local_main} in Section~\ref{sec:ablation} reports RULER by evaluation length. Table~\ref{tab:distant_local} gives the five-benchmark evaluation.
The local-only run also falls below ProLong. The controlled comparison is between the two matched subsets.

\subsection{Comparison with Other Synthetic Long-Context Data}\label{app:synthetic-baselines}

We next compare LDIS with two published methods that construct long-context training data from the same corpus, and test whether they are complementary.
Untie the Knots splits each sequence into chunks, shuffles them, and adds a task of restoring their order \citep{tian2025untie}.
NExtLong splits a document into meta-chunks and interleaves retrieved hard-negative chunks between them, training with plain next-token prediction \citep{gao2025nextlong}.
We apply each to the same ProLong rows that LDIS augments, following the authors' released code and hyperparameters. Appendix~\ref{app:baseline-details} gives the details.
For the combined runs, the existing ProLong-IS-Qwen QAs stay attached to their chunks while the chunks are rearranged by the baseline transform, so no new QA generation is required.
We also test the Dolma~3 Longmino mixture \citep{olmo3_2025}, a long-context training mixture built from a different source pool, with and without LDIS.

Table~\ref{tab:synthetic_main} in Section~\ref{sec:ablation} reports the results.
On Longmino, the smaller gain is consistent with a smaller QA dose. Only $20\%$ of Longmino rows are long single documents eligible for augmentation ($32{,}637$ of $164{,}957$), against $63\%$ for ProLong, because the mixture is dominated by short mid-training documents and by documents that already carry the corpus' own synthetic tasks.

\subsection{Baseline Implementation Details}\label{app:baseline-details}

\paragraph{Untie the Knots.}
We follow the official implementation and the paper's reported settings. In particular, $80\%$ of sequences are augmented, augmented sequences are split into 2 or 3 chunks per document at uniformly random positions, chunk order is shuffled while preserving each document's relative order, and the backtracing task appends the ordered chunk labels after the last chunk of each split document.
Knot and label tokens are excluded from the loss.
We port the transform to the Qwen tokenizer and apply it to the same rows that LDIS augments.

\paragraph{NExtLong.}
We follow the official implementation. Documents are split at newlines into meta-chunks of at most 2{,}048 characters, and hard negatives are retrieved from the same corpus with \texttt{jina-embeddings-v3} and inserted after each meta-chunk, with the number of negatives chosen so that the synthesized document reaches the target length.
Each negative is used at most once per document, and training uses plain next-token prediction over all tokens.

\paragraph{Longmino.}
We use the Dolma~3 Longmino mixture \citep{olmo3_2025}, tokenize it with the Qwen3.5 tokenizer and pack it to rows of 65{,}536 tokens, preserving the released mixture proportions.
Rows whose longest document has at least 32K tokens and carries none of the corpus's injected synthetic tasks are eligible for augmentation.
For ProLong, the pipeline in Section~\ref{sec:ldis-pipeline-practice} selects the three single-document domains listed in Table~\ref{tab:prolong-use-in-work}, each of whose 64K rows holds one document. Longmino has no such domains, so we use document length to identify comparable rows.

\paragraph{Combined runs.}
For Untie the Knots $+$ LDIS and NExtLong $+$ LDIS, the unit that the baseline transform rearranges is a chunk together with the QA attached to it, so each QA still follows the text it was generated from, and no QA is separated from its evidence.
QAs whose chunk is truncated at a sequence boundary are dropped.

%% file: sections/appendix/fa_layer_selection.tex
\newpage
\section{Selection of Retained Full-Attention Layers}
\label{sec:appendix-fa-selection}

\begin{figure}[H]
    \centering
    \input{figures/fa_layer_pair_ablation.tex}
    \caption{Pairwise screen for retained FA layers. Each cell reports the mean RULER accuracy over 4K, 8K, 16K, and 32K contexts when the indexed FA pair is retained and all other original FA layers use SWA-512. Diagonal cells retain a single FA layer. The three panels share one color scale, and outlined cells mark the 2FA choices used in our scaling experiments.}
    \label{fig:fa-layer-pair-ablation}
\end{figure}
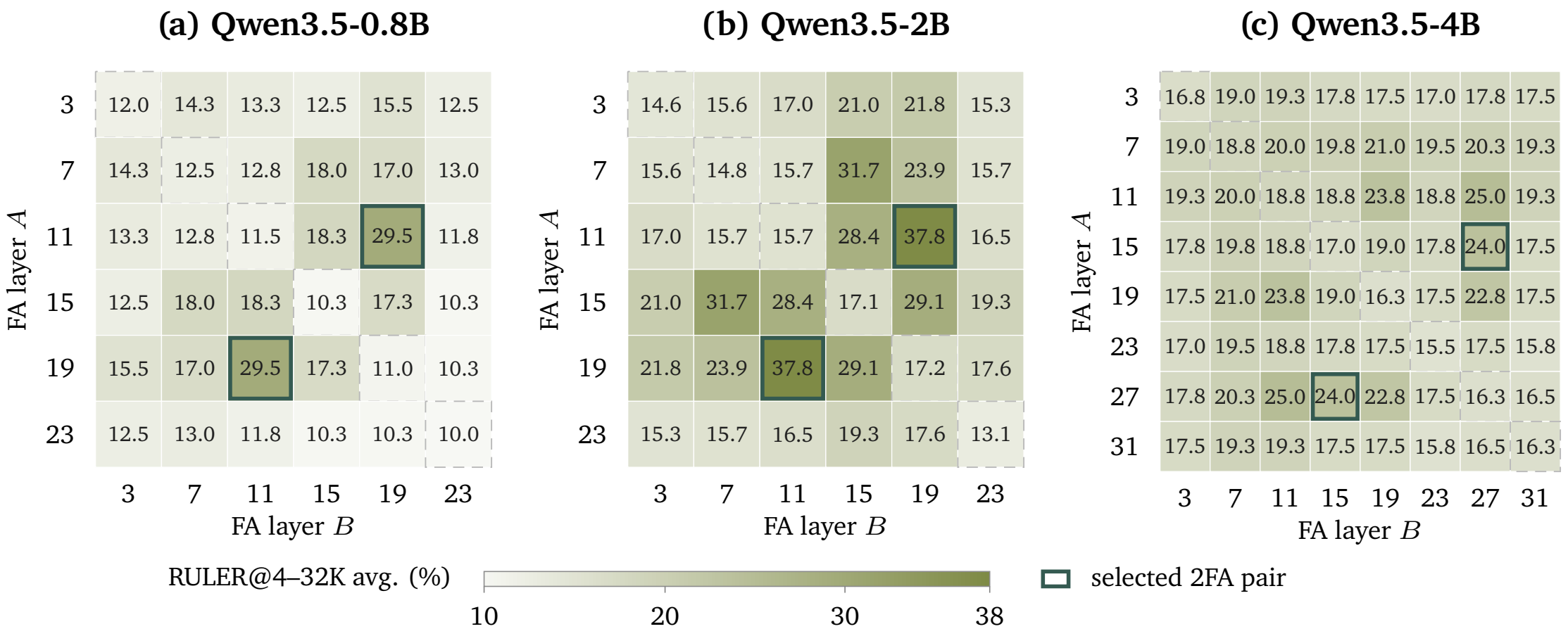

\paragraph{Pairwise screening.}
The 0.8B and 2B models have six candidate FA layers at zero-indexed layers $3$, $7$, $11$, $15$, $19$, and $23$.
The 4B model additionally includes layers $27$ and $31$.
For each candidate pair $\{a,b\}$, we retain these two layers as FA, replace the other FA layers with SWA using a 512-token window, and evaluate RULER at 4K, 8K, 16K, and 32K.
Figure~\ref{fig:fa-layer-pair-ablation} reports the RULER score mean over these four context lengths.
Off-diagonal cells correspond to 2FA pairs, while diagonal cells retain only one FA layer and serve as controls.

For both 0.8B and 2B, $\{11,19\}$ is the strongest pair.
This agreement suggests a stable relative-depth pattern: the third and fifth FA slots are preferred among the six candidates.
Mapping these relative positions to the eight FA slots of the 4B model gives the fourth and seventh slots, or $\{15,27\}$.
This pair scores within 1.0 point of the best 4B pair $\{11,27\}$, and is used for Qwen3.5-4B-SWA-2FA.
The screen is used only to choose layer locations; the final models use a 4K SWA window and undergo the full adaptation recipe described in Section~\ref{sec:qwen}.

\paragraph{Extension to 3FA.}
For the Qwen3.5-4B-SWA-3FA configuration, we conduct an analogous three-dimensional sweep over candidate FA-layer triplets using the same evaluation protocol.
We omit the full sweep results for brevity; the sweep selects layers $\{11,19,27\}$, which we use for Qwen3.5-4B-SWA-3FA.

%% file: figures/fa_layer_pair_ablation.tex
\begingroup
\definecolor{hmscale}{HTML}{7E8A45}
\definecolor{hmoutline}{HTML}{345A51}
\newcommand{\FAHeatmap}[8]{
  \foreach \score [count=\hmindex from 0] in {#6} {
    \pgfmathtruncatemacro{\hmrow}{floor(\hmindex/#3)}
    \pgfmathtruncatemacro{\hmcol}{mod(\hmindex,#3)}
    \pgfmathsetmacro{\hmx}{#1+\hmcol*#4}
    \pgfmathsetmacro{\hmy}{-\hmrow*#4}
    \pgfmathsetmacro{\hmshade}{max(6,min(100,6+94*(\score-10)/28))}
    \path[fill=hmscale!\hmshade!white, draw=white, line width=0.25pt]
      (\hmx,\hmy) rectangle ++(#4,-#4);
    \node[font=\fontsize{5.7}{6.0}\selectfont, text=black!88]
      at ({\hmx+#4/2},{\hmy-#4/2}) {\score};
    \pgfmathtruncatemacro{\hmdiagonal}{\hmrow==\hmcol ? 1 : 0}
    \ifnum\hmdiagonal=1
      \draw[black!28, densely dashed, line width=0.35pt]
        (\hmx,\hmy) rectangle ++(#4,-#4);
    \fi
    \pgfmathtruncatemacro{\hmselected}{
      ((\hmrow==#7) && (\hmcol==#8)) || ((\hmrow==#8) && (\hmcol==#7)) ? 1 : 0}
    \ifnum\hmselected=1
      \draw[hmoutline, line width=1.05pt]
        ({\hmx+0.025},{\hmy-0.025}) rectangle ++({#4-0.05},{-#4+0.05});
    \fi
  }
  \foreach \layer [count=\hmpos from 0] in {#5} {
    \pgfmathsetmacro{\hmlabelx}{#1+(\hmpos+0.5)*#4}
    \pgfmathsetmacro{\hmlabely}{-(\hmpos+0.5)*#4}
    \node[anchor=north, font=\scriptsize] at (\hmlabelx,{-#3*#4-0.04}) {\layer};
    \node[anchor=east, font=\scriptsize] at ({#1-0.07},\hmlabely) {\layer};
  }
  \node[font=\small\bfseries, anchor=south]
    at ({#1+#3*#4/2},0.16) {#2};
  \node[font=\scriptsize, anchor=north]
    at ({#1+#3*#4/2},{-#3*#4-0.33}) {FA layer $B$};
  \node[font=\scriptsize, rotate=90]
    at ({#1-0.72},{-#3*#4/2}) {FA layer $A$};
}

\begin{tikzpicture}
  \path[use as bounding box] (0.02,0.55) rectangle (14.65,-5.22);

  \FAHeatmap{0.80}{(a) Qwen3.5-0.8B}{6}{0.62}
    {3,7,11,15,19,23}
    {12.0,14.3,13.3,12.5,15.5,12.5,
     14.3,12.5,12.8,18.0,17.0,13.0,
     13.3,12.8,11.5,18.3,29.5,11.8,
     12.5,18.0,18.3,10.3,17.3,10.3,
     15.5,17.0,29.5,17.3,11.0,10.3,
     12.5,13.0,11.8,10.3,10.3,10.0}
    {2}{4}

  \FAHeatmap{5.80}{(b) Qwen3.5-2B}{6}{0.62}
    {3,7,11,15,19,23}
    {14.6,15.6,17.0,21.0,21.8,15.3,
     15.6,14.8,15.7,31.7,23.9,15.7,
     17.0,15.7,15.7,28.4,37.8,16.5,
     21.0,31.7,28.4,17.1,29.1,19.3,
     21.8,23.9,37.8,29.1,17.2,17.6,
     15.3,15.7,16.5,19.3,17.6,13.1}
    {2}{4}

  \FAHeatmap{10.80}{(c) Qwen3.5-4B}{8}{0.47}
    {3,7,11,15,19,23,27,31}
    {16.8,19.0,19.3,17.8,17.5,17.0,17.8,17.5,
     19.0,18.8,20.0,19.8,21.0,19.5,20.3,19.3,
     19.3,20.0,18.8,18.8,23.8,18.8,25.0,19.3,
     17.8,19.8,18.8,17.0,19.0,17.8,24.0,17.5,
     17.5,21.0,23.8,19.0,16.3,17.5,22.8,17.5,
     17.0,19.5,18.8,17.8,17.5,15.5,17.5,15.8,
     17.8,20.3,25.0,24.0,22.8,17.5,16.3,16.5,
     17.5,19.3,19.3,17.5,17.5,15.8,16.5,16.3}
    {3}{6}

  \node[anchor=east, font=\scriptsize] at (4.27,-4.77) {RULER@4--32K avg. (\%)};
  \shade[left color=hmscale!6!white, right color=hmscale]
    (4.45,-4.84) rectangle (9.20,-4.70);
  \draw[black!45, line width=0.3pt] (4.45,-4.84) rectangle (9.20,-4.70);
  \foreach \x/\lab in {4.45/10,6.15/20,7.84/30,9.20/38} {
    \draw[black!50, line width=0.3pt] (\x,-4.84) -- ++(0,-0.06);
    \node[anchor=north, font=\scriptsize] at (\x,-4.91) {\lab};
  }

  \path[fill=white, draw=hmoutline, line width=1.05pt]
    (9.70,-4.84) rectangle ++(0.24,0.14);
  \node[anchor=west, font=\scriptsize] at (10.03,-4.77) {selected 2FA pair};
\end{tikzpicture}
\endgroup\space

%% file: sections/appendix/inference_efficiency.tex
\newpage
\section{Inference Efficiency of Qwen3.5-SWA}
\label{sec:appendix-inference-efficiency}

This appendix details the inference-efficiency measurements in Table~\ref{tab:qwen35_swa_comparison}.
We compare Qwen3.5-4B with Qwen3.5-4B-SWA before adaptation, separating steady-state decoding, prefill, per-sequence cached state, and end-to-end serving performance.

\subsection{Setup and Implementation}

\paragraph{Models and attention configuration.}
The two models share the same weights.
Qwen3.5-4B has 24 Gated DeltaNet layers and eight FA layers at zero-indexed positions $\{3,7,11,15,19,23,27,31\}$.
Qwen3.5-4B-SWA retains FA at $\{15,27\}$ and replaces the other six FA layers with SWA of window size $w=4096$; the Gated DeltaNet layers are unchanged.
This is a configuration-only modification, without parameter updates.

\paragraph{Hardware and serving stack.}
All measurements use one NVIDIA H100 80GB HBM3 GPU, vLLM 0.16.1, and BF16 model weights and attention KV caches, without quantization or tensor parallelism.
CUDA graphs are enabled and prefix caching is disabled.
We set \texttt{gpu\_memory\_utilization} to $0.9$ and enable chunked prefill with \texttt{max\_num\_batched\_tokens}$=8192$.
A vLLM plugin implements the configured SWA layers using the standard Qwen3.5 attention block with a per-layer sliding window.
The hybrid KV-cache manager bounds the retained KV state for these layers, while the two FA layers retain the full context.
As an implementation check, the two models give identical token-wise prompt log-probabilities on a 4,032-token sequence, with maximum absolute difference zero and 100\% argmax agreement.
An 8,192-token control agrees within the initial window and diverges beyond it, as expected from the changed attention mask.

\paragraph{Workload.}
We use random-token prompts to control input length and greedy decoding with \texttt{ignore\_eos} so that requests remain active during timing.
The prompt lengths are $L\in\{4,16,32,64,128,256\}\mathrm{K}$, where $\mathrm{K}=1024$ tokens, and the requested batch sizes are shown in Table~\ref{tab:efficiency-decode-sweep}.
These fixed-shape workloads isolate inference costs; they do not measure task accuracy or represent a natural distribution of request lengths and stopping times.

\subsection{Measurement Protocol}

\paragraph{Steady-state decode throughput.}
We advance the engine through \texttt{LLMEngine.step()} after submitting all requests together.
Timing begins only after every request has produced its first token and the waiting queue is empty.
We then time 256 engine steps, recording how many sequences produce a token at each step to verify that the full batch remains active.
Decode throughput is the total number of tokens generated during this interval divided by its duration; average step latency is the duration divided by 256.
Each reported cell is the median of three repeats after a warm-up run.
This excludes the initial prefill period, including any decoding that chunked prefill interleaves with the admission of later requests.

\paragraph{Infeasible batches.}
If the KV budget cannot hold the requested batch, vLLM preempts some requests.
With \texttt{ignore\_eos}, the active requests do not finish and release their caches, so the remaining requests can starve.
The benchmark detects this condition when no additional request produces its first token for 256 steps.
We mark these configurations as infeasible rather than reporting preemption-and-recomputation rates as batch decode throughput.
Speedups are computed only when both models sustain the requested batch.

\paragraph{Prefill throughput and time to first token.}
We measure the interval from request submission until all requests have produced their first token and divide the total prompt-token count by this interval.
For batches larger than one, the interval also includes decoding interleaved with other requests' prefill.
We therefore report batch-one measurements in Table~\ref{tab:efficiency-prefill}, where the interval is the request's time to first token (TTFT).
These are request-level measurements, not isolated attention-kernel timings.

\paragraph{Cached-state memory and capacity.}
Memory denotes the analytic per-sequence attention KV cache plus fixed-size Gated DeltaNet convolution and recurrent states, not total GPU memory or model weights.
With four KV heads, head dimension 256, and two bytes per BF16 element, each attention layer stores $c_{\mathrm{KV}}=2\cdot4\cdot256\cdot2=4096$ bytes per cached token.
Let $M_{\mathrm{base}}(L)$ and $M_{\mathrm{SWA}}(L)$ denote the cached-state footprints of Qwen3.5-4B and Qwen3.5-4B-SWA, respectively.
Writing $M_{\mathrm{GDN}}$ for the context-independent state of all 24 Gated DeltaNet layers, these footprints in bytes are
\[
M_{\mathrm{base}}(L)=8c_{\mathrm{KV}}L+M_{\mathrm{GDN}},\qquad M_{\mathrm{SWA}}(L)=c_{\mathrm{KV}}\bigl(2L+6\min\{L,w\}\bigr)+M_{\mathrm{GDN}}.
\]
The analytic accounting uses FP32 Gated DeltaNet states, contributing approximately $0.05$ GiB in total.
We report memory in GiB ($2^{30}$ bytes).
Separately, we report the whole-request capacities obtained from the vLLM allocator logs under the same 90\% GPU-memory budget.
These capacities are not throughput-optimal batch sizes or guarantees of a serving latency target.
The allocator reserves $w-1+8192$ token positions for each windowed layer, rather than just $w$, and also accounts for cache grouping and allocation granularity; its capacity need not scale exactly as the analytic state size.

\subsection{Results}

\paragraph{Decode scaling.}
Table~\ref{tab:efficiency-decode-sweep} reports the full decode sweep.
At 64K, batch 16 is the largest tested batch that fits both models, with throughput increasing from 968 to 1,774 tokens/s ($1.83\times$).
At 256K, the corresponding common batch is four, with throughput increasing from 248 to 518 tokens/s ($2.09\times$).
At 4K, throughput differs by at most about 3\%; the larger gains emerge as context length and batch size increase.
This trend is consistent with reduced attention-cache traffic, although the sweep alone does not identify the hardware bottleneck or attribute small differences to a particular scheduler component.

\begin{table}[H]
\centering
\begin{minipage}{0.86\linewidth}
\centering
\small
\captionsetup{font=small,skip=6pt}
\setlength{\tabcolsep}{3pt}
\renewcommand{\arraystretch}{0.94}
\caption{Steady-state decode throughput on one H100. Ratios are Qwen3.5-4B-SWA / Qwen3.5-4B, computed from the displayed throughputs.}
\label{tab:efficiency-decode-sweep}
\begin{tabularx}{\linewidth}{>{\raggedright\arraybackslash}p{0.10\linewidth}>{\raggedright\arraybackslash}p{0.28\linewidth}*{5}{>{\raggedleft\arraybackslash}X}}
\toprule[0.6pt]
\multirow{2}{*}{\textbf{Context}} & \multirow{2}{*}{\textbf{Model}} & \multicolumn{5}{c}{\textbf{Decode throughput (tokens/s)} $\uparrow$} \\
\cmidrule(l){3-7}
& & $B=1$ & $B=8$ & $B=16$ & $B=32$ & $B=64$ \\
\midrule[0.35pt]
& \textcolor{black!70}{Qwen3.5-4B} & 219 & 1,461 & 2,550 & 4,151 & 6,238 \\
\rowcolor{nvgreen!5}\cellcolor{white} & \textcolor{nvgreen!65!black}{\textbf{Qwen3.5-4B-SWA}} & 213 & 1,427 & 2,503 & 4,098 & 6,259 \\
\multirow{-3}{*}{\textbf{4K}} & \textcolor{black!60}{\textit{Ratio}} & \textcolor{black!60}{0.97$\times$} & \textcolor{black!60}{0.98$\times$} & \textcolor{black!60}{0.98$\times$} & \textcolor{black!60}{0.99$\times$} & \textcolor{black!60}{1.00$\times$} \\
\addlinespace[3pt]
& \textcolor{black!70}{Qwen3.5-4B} & 213 & 1,227 & 1,912 & 2,700 & 3,432 \\
\rowcolor{nvgreen!5}\cellcolor{white} & \textcolor{nvgreen!65!black}{\textbf{Qwen3.5-4B-SWA}} & 211 & 1,361 & 2,311 & 3,667 & 5,187 \\
\multirow{-3}{*}{\textbf{16K}} & \textcolor{black!60}{\textit{Ratio}} & \textcolor{black!60}{0.99$\times$} & \textcolor{black!60}{1.11$\times$} & \textcolor{black!60}{1.21$\times$} & \textcolor{black!60}{1.36$\times$} & \textcolor{black!60}{1.51$\times$} \\
\addlinespace[3pt]
& \textcolor{black!70}{Qwen3.5-4B} & 212 & 1,041 & 1,466 & 1,854 & \textcolor{black!45}{$\dagger$} \\
\rowcolor{nvgreen!5}\cellcolor{white} & \textcolor{nvgreen!65!black}{\textbf{Qwen3.5-4B-SWA}} & 209 & 1,311 & 2,134 & 3,157 & 4,226 \\
\multirow{-3}{*}{\textbf{32K}} & \textcolor{black!60}{\textit{Ratio}} & \textcolor{black!60}{0.99$\times$} & \textcolor{black!60}{1.26$\times$} & \textcolor{black!60}{1.46$\times$} & \textcolor{black!60}{1.70$\times$} & \textcolor{black!35}{--} \\
\addlinespace[3pt]
& \textcolor{black!70}{Qwen3.5-4B} & 189 & 764 & 968 & \textcolor{black!45}{$\dagger$} & \textcolor{black!45}{$\dagger$} \\
\rowcolor{nvgreen!5}\cellcolor{white} & \textcolor{nvgreen!65!black}{\textbf{Qwen3.5-4B-SWA}} & 205 & 1,155 & 1,774 & 2,455 & 3,072 \\
\multirow{-3}{*}{\textbf{64K}} & \textcolor{black!60}{\textit{Ratio}} & \textcolor{black!60}{1.08$\times$} & \textcolor{black!60}{1.51$\times$} & \textcolor{black!60}{1.83$\times$} & \textcolor{black!35}{--} & \textcolor{black!35}{--} \\
\addlinespace[3pt]
& \textcolor{black!70}{Qwen3.5-4B} & 167 & 491 & \textcolor{black!45}{$\dagger$} & \textcolor{black!45}{$\dagger$} & \textcolor{black!35}{--} \\
\rowcolor{nvgreen!5}\cellcolor{white} & \textcolor{nvgreen!65!black}{\textbf{Qwen3.5-4B-SWA}} & 196 & 962 & 1,371 & 1,728 & \textcolor{black!35}{--} \\
\multirow{-3}{*}{\textbf{128K}} & \textcolor{black!60}{\textit{Ratio}} & \textcolor{black!60}{1.17$\times$} & \textcolor{black!60}{1.96$\times$} & \textcolor{black!35}{--} & \textcolor{black!35}{--} & \textcolor{black!35}{--} \\
\addlinespace[3pt]
& \textcolor{black!70}{Qwen3.5-4B} & 134 & \textcolor{black!45}{$\dagger$} & \textcolor{black!45}{$\dagger$} & \textcolor{black!35}{--} & \textcolor{black!35}{--} \\
\rowcolor{nvgreen!5}\cellcolor{white} & \textcolor{nvgreen!65!black}{\textbf{Qwen3.5-4B-SWA}} & 184 & 738 & 933 & \textcolor{black!35}{--} & \textcolor{black!35}{--} \\
\multirow{-3}{*}{\textbf{256K}} & \textcolor{black!60}{\textit{Ratio}} & \textcolor{black!60}{1.37$\times$} & \textcolor{black!35}{--} & \textcolor{black!35}{--} & \textcolor{black!35}{--} & \textcolor{black!35}{--} \\
\bottomrule[0.6pt]
\end{tabularx}
\vspace{3pt}
{\footnotesize\raggedright
256K, $B=4$, Qwen3.5-4B = 248, Qwen3.5-4B-SWA = 518 tokens/s (2.09$\times$).\par
$\dagger$: the requested batch does not fit; --: not measured or ratio unavailable.\par}
\end{minipage}
\end{table}

\paragraph{Memory and concurrent capacity.}
Table~\ref{tab:efficiency-memory} separates the analytic state size from allocator-reported capacity.
At 64K, per-sequence state decreases from 2.05 to 0.64 GiB, while the concurrent-request capacity increases from 27 to 68.
At 256K, the corresponding values are 8.05 versus 2.14 GiB and seven versus 26 requests.
The analytic reduction approaches $4\times$ as $L$ grows, because the leading full-context KV term is proportional to eight versus two FA layers.
This asymptotic statement concerns cached-state memory, not an equivalent speedup for the entire model.

\begin{table}[H]
\centering
\begin{minipage}{0.80\linewidth}
\centering
\small
\captionsetup{font=small,skip=6pt}
\setlength{\tabcolsep}{3pt}
\renewcommand{\arraystretch}{1.00}
\caption{Per-sequence cached state and allocator-reported capacity at 90\% GPU-memory utilization. State excludes model weights and workspaces. Factors use the displayed values.}
\label{tab:efficiency-memory}
\begin{tabularx}{\linewidth}{>{\raggedright\arraybackslash}p{0.28\linewidth}*{6}{>{\raggedleft\arraybackslash}X}}
\toprule[0.6pt]
\textbf{Model} & \textbf{4K} & \textbf{16K} & \textbf{32K} & \textbf{64K} & \textbf{128K} & \textbf{256K} \\
\midrule[0.35pt]
\multicolumn{7}{l}{\textbf{Cached state (GiB/seq) $\downarrow$}} \\
\textcolor{black!70}{Qwen3.5-4B} & 0.17 & 0.55 & 1.05 & 2.05 & 4.05 & 8.05 \\
\rowcolor{nvgreen!5}\textcolor{nvgreen!65!black}{\textbf{Qwen3.5-4B-SWA}} & 0.17 & 0.27 & 0.39 & 0.64 & 1.14 & 2.14 \\
\textcolor{black!60}{\textit{Reduction}} & \textcolor{black!60}{1.00$\times$} & \textcolor{black!60}{2.04$\times$} & \textcolor{black!60}{2.69$\times$} & \textcolor{black!60}{3.20$\times$} & \textcolor{black!60}{3.55$\times$} & \textcolor{black!60}{3.76$\times$} \\
\addlinespace[4pt]
\multicolumn{7}{l}{\textbf{Concurrent requests $\uparrow$}} \\
\textcolor{black!70}{Qwen3.5-4B} & 143 & 77 & 48 & 27 & 14 & 7 \\
\rowcolor{nvgreen!5}\textcolor{nvgreen!65!black}{\textbf{Qwen3.5-4B-SWA}} & 139 & 115 & 93 & 68 & 44 & 26 \\
\textcolor{black!60}{\textit{Gain}} & \textcolor{black!60}{0.97$\times$} & \textcolor{black!60}{1.49$\times$} & \textcolor{black!60}{1.94$\times$} & \textcolor{black!60}{2.52$\times$} & \textcolor{black!60}{3.14$\times$} & \textcolor{black!60}{3.71$\times$} \\
\bottomrule[0.6pt]
\end{tabularx}
\end{minipage}
\end{table}

\paragraph{Prefill and serving.}
Batch-one prefill throughput increases from 47,900 to 57,900 tokens/s at 64K, and from 25,200 to 46,500 tokens/s at 256K (Table~\ref{tab:efficiency-prefill}).
The corresponding TTFT decreases from 1.37 to 1.13 seconds and from 10.41 to 5.64 seconds.
Replacing six FA layers reduces their attention cost from $\mathcal{O}(L^2)$ to $\mathcal{O}(Lw)$; however, the two retained FA layers still have quadratic prefill cost, so the complete model is not linear in context length.

\begin{table}[H]
\centering
\begin{minipage}{0.80\linewidth}
\centering
\small
\captionsetup{font=small,skip=6pt}
\setlength{\tabcolsep}{3pt}
\renewcommand{\arraystretch}{1.00}
\caption{Batch-one prefill throughput and time to first token. Throughput is prompt tokens divided by TTFT; speedup and latency-reduction factors use the displayed values.}
\label{tab:efficiency-prefill}
\begin{tabularx}{\linewidth}{>{\raggedright\arraybackslash}p{0.28\linewidth}*{6}{>{\raggedleft\arraybackslash}X}}
\toprule[0.6pt]
\textbf{Model} & \textbf{4K} & \textbf{16K} & \textbf{32K} & \textbf{64K} & \textbf{128K} & \textbf{256K} \\
\midrule[0.35pt]
\multicolumn{7}{l}{\textbf{Prefill ($10^3$ tokens/s) $\uparrow$}} \\
\textcolor{black!70}{Qwen3.5-4B} & 59.4 & 62.4 & 57.9 & 47.9 & 37.5 & 25.2 \\
\rowcolor{nvgreen!5}\textcolor{nvgreen!65!black}{\textbf{Qwen3.5-4B-SWA}} & 59.6 & 63.6 & 62.4 & 57.9 & 54.4 & 46.5 \\
\textcolor{black!60}{\textit{Speedup}} & \textcolor{black!60}{1.00$\times$} & \textcolor{black!60}{1.02$\times$} & \textcolor{black!60}{1.08$\times$} & \textcolor{black!60}{1.21$\times$} & \textcolor{black!60}{1.45$\times$} & \textcolor{black!60}{1.85$\times$} \\
\addlinespace[4pt]
\multicolumn{7}{l}{\textbf{TTFT (s) $\downarrow$}} \\
\textcolor{black!70}{Qwen3.5-4B} & 0.07 & 0.26 & 0.57 & 1.37 & 3.49 & 10.41 \\
\rowcolor{nvgreen!5}\textcolor{nvgreen!65!black}{\textbf{Qwen3.5-4B-SWA}} & 0.07 & 0.26 & 0.53 & 1.13 & 2.41 & 5.64 \\
\textcolor{black!60}{\textit{Reduction}} & \textcolor{black!60}{1.00$\times$} & \textcolor{black!60}{1.00$\times$} & \textcolor{black!60}{1.08$\times$} & \textcolor{black!60}{1.21$\times$} & \textcolor{black!60}{1.45$\times$} & \textcolor{black!60}{1.85$\times$} \\
\bottomrule[0.6pt]
\end{tabularx}
\end{minipage}
\end{table}

For an end-to-end check, we run \texttt{vllm serve} with \texttt{vllm bench serve} using random 64K-token inputs, 256 output tokens, and concurrency limits of 8, 16, or 32.
Each run contains twice as many requests as its concurrency limit.
Table~\ref{tab:efficiency-serving} reports total output throughput, mean time per output token (TPOT), and mean TTFT.
Output throughput improves by $1.27$--$1.34\times$, and TPOT decreases by approximately 29--30\% at concurrency 16 and 32.
These gains are smaller than the decode-only speedups because the end-to-end workload also includes long-prompt prefill, and a request's inter-token latency can include prefill chunks scheduled for other requests.
Unlike the nonterminating decode stress test, this workload allows requests to finish and release their caches; a concurrency limit of 32 therefore does not imply that all 32 requests decode simultaneously.
The results characterize this hardware, software stack, and workload, rather than establishing hardware-independent speedup ratios.

\begin{table}[H]
\centering
\begin{minipage}{0.82\linewidth}
\centering
\small
\captionsetup{font=small,skip=6pt}
\setlength{\tabcolsep}{3pt}
\renewcommand{\arraystretch}{1.00}
\caption{Online serving on one H100 with 64K input and 256 output tokens per request. Output throughput includes the full benchmark wall time, unlike the decode-only throughput in Table~\ref{tab:efficiency-decode-sweep}.}
\label{tab:efficiency-serving}
\begin{tabularx}{\linewidth}{>{\raggedright\arraybackslash}p{0.18\linewidth}>{\raggedright\arraybackslash}p{0.28\linewidth}*{3}{>{\raggedleft\arraybackslash}X}}
\toprule[0.6pt]
\textbf{Concurrency} & \textbf{Model} & \makecell[r]{\textbf{Throughput} $\uparrow$\\(tokens/s)} & \makecell[r]{\textbf{Mean TPOT} $\downarrow$\\(ms)} & \makecell[r]{\textbf{Mean TTFT} $\downarrow$\\(s)} \\
\midrule[0.35pt]
& \textcolor{black!70}{Qwen3.5-4B} & 145.0 & 30.8 & 6.1 \\
\rowcolor{nvgreen!5}\cellcolor{white}\multirow{-2}{*}{\textbf{8}} & \textcolor{nvgreen!65!black}{\textbf{Qwen3.5-4B-SWA}} & 184.5 & 23.0 & 5.1 \\
\addlinespace[3pt]
& \textcolor{black!70}{Qwen3.5-4B} & 147.6 & 65.4 & 10.6 \\
\rowcolor{nvgreen!5}\cellcolor{white}\multirow{-2}{*}{\textbf{16}} & \textcolor{nvgreen!65!black}{\textbf{Qwen3.5-4B-SWA}} & 192.5 & 46.5 & 9.0 \\
\addlinespace[3pt]
& \textcolor{black!70}{Qwen3.5-4B} & 143.8 & 144.2 & 19.1 \\
\rowcolor{nvgreen!5}\cellcolor{white}\multirow{-2}{*}{\textbf{32}} & \textcolor{nvgreen!65!black}{\textbf{Qwen3.5-4B-SWA}} & 193.1 & 102.9 & 15.6 \\
\bottomrule[0.6pt]
\end{tabularx}
\end{minipage}
\end{table}

%% file: sections/appendix/related_work.tex
\Needspace{0.85\textheight}
\newpage
\section{Additional Related Work}
\label{sec:appendix-related-work}

We expand on the comparisons in Section~\ref{sec:intro} and place LDIS in the context of long-context extension and architectural adaptation.

\paragraph{Long-context extension and training data.}
Early context-window extension methods primarily address positional generalization.
Position Interpolation rescales position indices into the range observed during pretraining, while YaRN uses frequency-dependent interpolation to improve extension efficiency \citep{chen2023positioninterpolation,peng2024yarn}.
LongRoPE searches for non-uniform rescaling factors and applies progressive extension, whereas PoSE exposes short training sequences to skipped positions sampled from the target context range \citep{ding2024longrope,zhu2024pose}.
Beyond positional changes, LongLoRA reduces adaptation cost with shifted sparse attention, and LongRecipe combines token selection, transformed position indices, and data replay \citep{chen2024longlora,hu2025longrecipe}.
Subsequent work shows that positional extension alone does not guarantee effective use of long inputs: continual-pretraining performance also depends on the sequence-length curriculum, domain balance, and amount of long-form data \citep{xiong2024effective,fu2024dataengineering}.
ProLong further studies these choices under broad downstream evaluation and constructs a training mixture from books, code repositories, textbooks, and high-quality short-context data \citep{gao2025train}.
We adopt ProLong as a base corpus, preserve its domain mixture, and instead study how the supervision carried by each fixed-length sequence can be strengthened under matched student-token budgets.

\paragraph{Long-context data curation and synthesis.}
Recent methods improve long-context supervision either by selecting examples with genuine long-range dependencies or by constructing synthetic long-context tasks.
LADM and LongAttn use attention-derived dependency signals to select native sequences and retain the source text \citep{chen2025ladm,wu2025longattn}. NExtLong inserts retrieved hard-negative chunks and trains with next-token prediction \citep{gao2025nextlong}. Untie the Knots shuffles chunks and adds the task of restoring their order \citep{tian2025untie}.
For alignment, LongLoRA introduces the LongAlpaca dataset, and LongAlign expands task diversity together with packing and loss-weighting strategies \citep{chen2024longlora,bai2024longalign}.
IN$^2$ mixes answer-bearing segments with distractors, ChatQA~2 inserts answer-grounding summaries into long sources, and hierarchical synthesis constructs multi-document QA data at million-token scale \citep{an2024fullyutilize,xu2025chatqa2,he2025hierarchical}.
MIMG further generates and verifies multi-hop questions over long documents \citep{chen2025mimg}.
Concurrent work by \citet{xu2026beyondreward} constructs an eight-dataset mixture spanning retrieval, multi-evidence synthesis, and reasoning for long-context reinforcement learning with a minimal outcome-based Group Relative Policy Optimization (GRPO) objective.
These approaches primarily improve document or task selection and form document-level training instances, including for post-training reasoning.
Our pipeline instead preserves the order of the retained source text and inserts prefix-grounded QA probes at multiple causal positions, providing intermediate supervision throughout the recurrent-state trajectory during pretraining, continual training, or architectural adaptation.

\paragraph{Synthetic supervision and context distillation.}
Model-generated supervision provides a scalable alternative to manually annotated instruction data.
Self-Instruct bootstraps instruction--input--output triples from a small seed set, while instruction backtranslation assigns model-generated instructions to naturally occurring text and iteratively curates the resulting examples \citep{wang2023selfinstruct,li2024instructionbacktranslation}.
Instruction Pre-Training extends document-conditioned synthesis to pretraining by augmenting raw corpora with generated instruction--response pairs \citep{cheng2024instructionpretraining}.
More broadly, distillation transfers teacher distributions or sequences, behavior conditioned on privileged context, or feedback on student-generated trajectories \citep{hinton2015distilling,kim2016sequencekd,snell2022distillingcontext,agarwal2024onpolicy}.
Self-training can also bootstrap from a model's own candidates, including for long-context reasoning \citep{li2024sealong}.
The closest conceptual precursor to our method is Cartridges, whose Self-Study procedure generates synthetic conversations about a corpus and distills full-context behavior into a compact, corpus-specific KV-cache representation \citep{eyuboglu2025cartridges}.
It motivates using task-oriented synthetic supervision to learn compressed representations that preserve useful document information.
LDIS brings this idea to shared model-parameter training: prefix-grounded QA is interleaved with the original document, and answer supervision is normalized separately from document next-token prediction.
Interleaving changes the distribution of prefixes and targets encountered during training, encouraging finite-state recurrent layers to retain earlier information for use at multiple positions.
Separate normalization gives these targets explicit weight despite their small share of the sequence.
The method keeps the student training-token budget fixed and can use either an external teacher or an internally trained checkpoint.

\paragraph{Efficient long-context architectures.}
State-space and linear-recurrent sequence mixers compress preceding tokens into a fixed-size state, avoiding the sequence-length-dependent KV cache of full attention.
Mamba-2 connects selective SSMs with structured masked attention through state-space duality, while Gated DeltaNet augments its decayed recurrence with delta-rule memory edits \citep{dao2024transformersssmsgeneralizedmodels,yang2024gateddeltanetworks}.
Sliding-window attention offers a complementary mechanism that preserves exact softmax interactions within a bounded local window \citep{beltagy2020longformerlongdocumenttransformer}.
Griffin and Samba combine gated recurrence or Mamba with local attention, while Jamba and Hymba explore layer-wise and intra-layer mixtures of SSM and attention components \citep{de2024griffin,ren2025samba,lieber2024jambahybridtransformermambalanguage,dong2025hymba}.
Recent large-scale hybrids include Nemotron-H, Kimi Linear, and Qwen3.5 \citep{nvidia2025nemotronhfamilyaccurateefficient,kimiteam2025kimilinear,qwen2026qwen35collection}.
The bounded memory of their recurrent or local-attention components motivates our architecture-aware data design.
A detailed comparison of recent adaptation approaches that form the closest architectural context for our work is provided in Table~\ref{tab:related_sparse_hybrid}.

\paragraph{Adapting pretrained models to efficient architectures.}
Earlier work converts pretrained Transformers into RNNs by replacing attention and then fine-tuning the modified network \citep{kasai2021finetuning}.
Recent conversion methods use cross-architecture distillation, attention transfer with low-rank adaptation, or direct gated-recurrent linearization \citep{wang2024mambainllama,zhang2025lolcats,lan2025liger}.
Recent adaptation methods replace or sparsify attention and repair the resulting mismatch through lightweight fine-tuning, distillation, or continued training \citep{yu2025swaa,team2026minicpm,pan2026spikingbrain2,zhou2026full}.
LDIS complements these architectural changes by modifying the training data and objective for bounded recurrent and local memory.

\Needspace{0.85\textheight}
Table~\ref{tab:related_sparse_hybrid} compares attention-only sparsification and Transformer-to-hybrid conversion.

\begin{table}[H]
\centering
\small
\captionsetup{font=small,skip=6pt}
\setlength{\tabcolsep}{5pt}
\renewcommand{\arraystretch}{1.05}
\caption{Adaptation of pretrained models for efficient long-context inference, distinguished by architectural changes and training strategy. SWA denotes sliding-window attention; KV denotes key--value.}
\label{tab:related_sparse_hybrid}
\begin{tabularx}{\linewidth}{@{}>{\raggedright\arraybackslash}p{0.24\linewidth}>{\raggedright\arraybackslash}p{0.17\linewidth}>{\raggedright\arraybackslash}p{0.31\linewidth}>{\raggedright\arraybackslash}X@{}}
\toprule[0.6pt]
\textbf{Work}\par\textcolor{black!60}{Starting model}
& \textbf{Adaptation}
& \textbf{Attention / memory}
& \textbf{Training strategy} \\
\midrule[0.35pt]

\textbf{SWAA}\par
\tablecitep{yu2025swaa}\par
\textcolor{black!70}{Full-attention Transformers}
& Attention-only sparsification\par\textcolor{black!60}{No recurrent layers.}
&
SWA with optional sink tokens; full attention retained in selected layers or during decoding.
&
SWA-aware long-context fine-tuning; self-distillation for thinking models. \\

\addlinespace[8pt]

\textbf{MiniCPM-SALA}\par
\tablecitep{team2026minicpm}\par
\textcolor{black!70}{MiniCPM-4.0 intermediate checkpoint}
& Transformer-to-hybrid conversion
&
Layer-selected mix of InfLLM-V2 sparse attention and Lightning Attention (linear).
&
Conversion, continual pretraining with long-context extension, then supervised fine-tuning. \\

\addlinespace[8pt]

\textbf{SpikingBrain2.0}\par
\tablecitep{pan2026spikingbrain2}\par
\textcolor{black!70}{Qwen3-4B-Instruct-2507; Qwen3-VL-4B-Instruct}
& Transformer-to-hybrid conversion
&
MoBA over the uncompressed KV cache; SSE-GDN over compressed recurrent states with an auxiliary SWA branch; final layer retains full attention.
&
Language model: distillation, progressive context extension, then general and reasoning fine-tuning.\par
Vision--language model: distillation and supervised fine-tuning. \\

\addlinespace[8pt]

\textbf{RTPurbo}\par
\textcolor{black!70}{\textit{Full Attention Strikes Back}}\par
\tablecitep{zhou2026full}\par
\textcolor{black!70}{Qwen3-Coder-30B-A3B; Qwen3-30B-A3B-Think}
& Attention-only sparsification\par\textcolor{black!60}{No recurrent layers.}
&
Local heads: sink tokens and SWA.\par
Retrieval heads: full attention at prefill; indexed dynamic top-$p$ token selection at decoding.
&
Indexer training, then self-distillation from the full-attention model. \\

\bottomrule[0.6pt]
\end{tabularx}
\end{table}